\documentclass[journal]{IEEEtran}

\ifCLASSINFOpdf
\else
\usepackage[dvips]{graphicx}
\fi
\usepackage{url}
\usepackage{multirow}
\usepackage{subfig}
\usepackage{cite}
\usepackage{graphicx}
\usepackage{xcolor}
\usepackage[normalem]{ulem}
\newcommand{\dsout}{\bgroup\markoverwith{\textcolor{red}{\rule[0.5ex]{0.3em}{0.5pt}}\kern0.15em}\ULon}
\newcommand{\deltxt}[1]{\ignorespaces}
\newcommand{\addtxt}[1]{#1}
\usepackage{graphicx}
\usepackage{textcomp}
\usepackage{algorithmicx}
\usepackage{float}
\usepackage{amsmath}
\usepackage{amsfonts}
\usepackage{amssymb}
\usepackage{multicol}
\usepackage{placeins}
\usepackage{graphicx}
\definecolor{linkpurple}{RGB}{91,44,131}
\usepackage{hyperref}
\hypersetup{colorlinks=true, allcolors=black, urlcolor=linkpurple}

\begin{document}

\title{Use, Fuse, but Reduce: Low-Parametric Range-Doppler and Range-Angle Feature Fusion for mmWave Hand Gesture Recognition}

\author{Gaurav Jaswal \IEEEmembership{Member,~IEEE}, Aman Verma, Shivraj Bhalekar, Seshan Srirangarajan, \IEEEmembership{Senior Member, IEEE},
and Sumantra {Dutta~Roy}, \IEEEmembership{Senior Member, IEEE}
\thanks{Gaurav Jaswal,  is with  Division of Digital Forensics at Directorate of Forensics Services Himachal Pradesh, Shimla 171218, Himachal Pradesh, India (e-mails: {\tt
er.shgaurav@gmail.com}).}
\thanks{Aman Verma  and Sumantra {Dutta~Roy} are with the
Department of Electrical Engineering, Indian
 Institute of Technology Delhi, Hauz Khas, New Delhi 110016, India (e-mails:
 { \tt eez227536@ee.iitd.ac.in},   {\tt sumantra@ee.iitd.ac.in} ).}
\thanks{Shivraj Bhalekar is with Department of Computer Science and Engineering, Indian Institute of Information Technology Nagpur 141108, Maharashtra, India (e-mail: {\tt shivrajbhalekar2991@gmail.com}}
\thanks{Seshan Srirangarajan is with the Department of Electrical Engineering and
Bharti School of Telecommunication Technology and Management, IIT Delhi,
New Delhi 110016, India (e-mail: { \tt seshan@ee.iird.ac.in}}
}

\markboth{}
{ \MakeLowercase{\textit{}}}
\maketitle

\begin{abstract}
Millimeter-wave (mmWave) radar-based hand gesture recognition (HGR) is increasingly used for human--computer interaction (HCI), creating a need for models that provide high discriminative capability with low computational complexity for deployment on resource-constrained edge devices. However, Range--Doppler Images (RDIs) primarily encode motion information and do not explicitly represent the angular orientation of hand movements, causing fine-grained micro-gestures to exhibit similar range--Doppler signatures. To address this limitation, we propose the Lightweight Fused Range--Angle--Doppler Network (L-FRADNet), a dual-stream 3D-CNN that jointly exploits spatial information from Range--Angle Images (RAIs) and motion information from RDIs. The two streams employ lightweight domain-specific backbones based on channel tensorization and depthwise (2+1)D convolutions, followed by a Multi-scale Efficient Channel Attention (MSECA) module and a lightweight Gesture Modeling Network (GMN) for multi-scale temporal modeling. ArcFace loss is employed during training to improve feature discriminability by promoting intra-class compactness and inter-class separation. Experiments on the Soli and TinyRadar benchmark datasets demonstrate that L-FRADNet achieves superior recognition accuracy compared with existing single-modality and dual-modality methods while maintaining a compact model size. We further evaluate its generalization using cross-user, cross-session, and cross-radar protocols, and investigate its robustness under receiver-occlusion conditions. The complete fusion model contains only 1.40 million parameters and occupies 16.50 MB, yielding up to a 97\% reduction in model size relative to state-of-the-art (SOTA) models.
 \addtxt{The source code is publicly available at \href{https://github.com/AmanVerma2307/radarHCI}{https://github.com/AmanVerma2307/radarHCI}.}
\end{abstract}


\IEEEpeerreviewmaketitle

\section{Introduction}

\begin{figure}[!ht]
    \small
    \centering
    \includegraphics[width=1.0\linewidth]{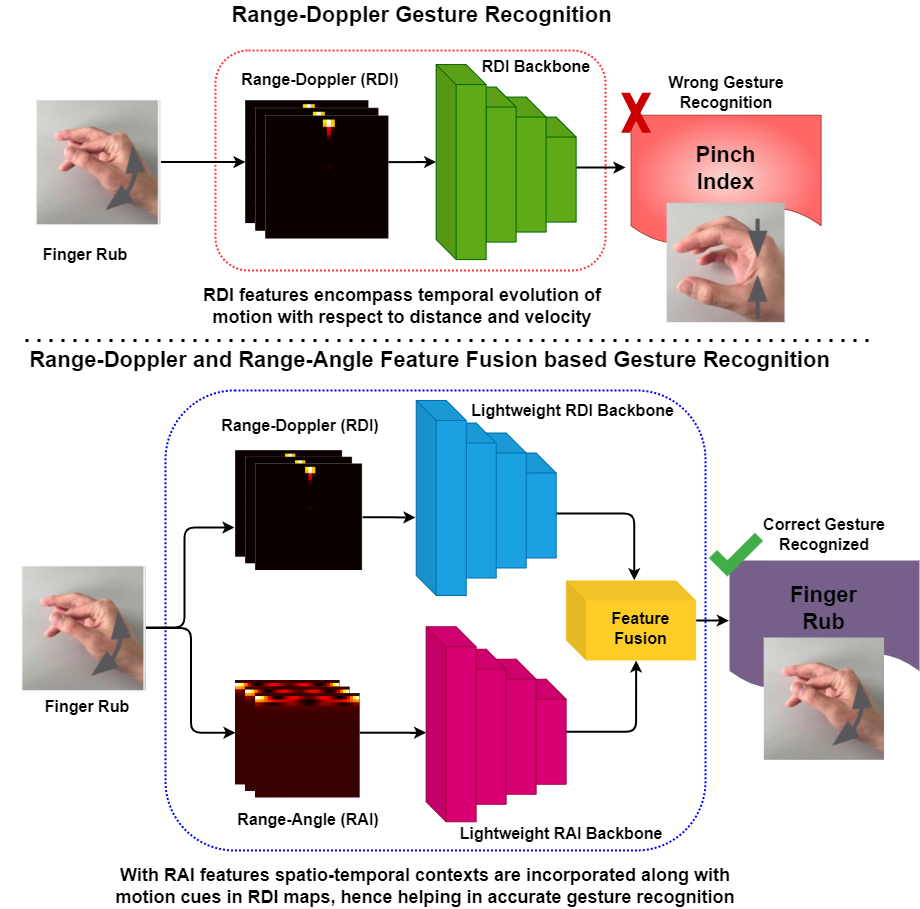}
    \caption{Illustration of the limitations of RDI-only representations and the benefit of RDI--RAI feature fusion for distinguishing similar micro-gestures. Top: Finger Rub is misclassified as Pinch Index using RDI features alone. Bottom: Fusing RDI and RAI features enables correct recognition of Finger Rub.}
    \label{fig:ps}
\end{figure}

Frequency-Modulated Continuous Wave (FMCW) millimeter-wave (mmWave) radar has emerged as a promising technology for contactless hand gesture recognition (HGR), enabling intuitive human--computer interaction (HCI) in consumer and embedded systems. Unlike RGB or depth cameras, radar-based sensing is inherently less affected by challenging illumination conditions, including poor lighting and backlit environments, and is less constrained by field-of-view limitations \cite{wang2016interacting,lien2016soli}. These advantages make radar-based interaction attractive for applications ranging from autonomous driving assistance and sign-language recognition to human activity and motion analysis \cite{uzen2026rgb, hok2026system, wang2022adaptive,feng2025cmdn,dhingra2019res3atn, kurtouglu2025human}.

Despite these advantages, achieving reliable recognition of fine-grained hand gestures remains challenging. Conventional radar-based HGR approaches primarily exploit Range--Doppler Images (RDIs), which characterize the temporal evolution of hand motion through range and radial velocity information \cite{wang2016interacting,lien2016soli}. Although these representations capture important motion characteristics, they provide limited information about the angular orientation of hand movements. Consequently, gestures with similar range--Doppler signatures, particularly fine-grained micro-gestures involving subtle finger movements, can be difficult to distinguish \cite{zhang2018latern,berenguer2019gesturevlad,jaswal2021range}. Robust recognition therefore requires jointly capturing the temporal evolution of motion and the spatial orientation of the hand.

Range--Angle Images (RAIs) provide complementary spatial information that can improve the discrimination of such gestures \cite{yu2020mmwave,qiao2025radradar}. In particular, angular trajectories can reveal differences in hand orientation that may not be sufficiently represented in RDIs. Integrating RAI features with conventional RDI representations can therefore provide a richer description of gesture dynamics. As illustrated in Fig.~\ref{fig:ps}, gestures such as Finger Rub and Pinch Index can exhibit similar RDI characteristics, leading to misclassification when motion information is considered alone. Incorporating complementary range--angle information helps resolve this ambiguity. However, effectively exploiting these representations introduces an additional challenge: feature fusion and temporal modeling can substantially increase computational and memory requirements, limiting their applicability to resource-constrained devices. Furthermore, practical radar-based interfaces must account for variations in user viewpoint and partial receiver occlusion, which can degrade recognition performance \cite{dhingra2019res3atn,hazra2019short}. Thus, an important research challenge is to develop discriminative spatio-temporal representations while maintaining a compact computational footprint.

To address these challenges, we propose the \textbf{Lightweight Fused Range-Angle-Doppler Network (L-FRADNet)}, a dual-stream 3D convolutional neural network that jointly exploits motion information from RDIs and complementary spatial-orientation information from RAIs derived from the same radar data. The two representations are processed using independent, domain-specific lightweight backbones. The RDI backbone employs Channel Tensorization (CT) convolutions \cite{li2021ctnet} to reduce channel-wise parameter redundancy, whereas the RAI backbone uses depthwise separable $(2+1)$D convolutions \cite{kim2025lightweight} to efficiently extract spatial and temporal features. The resulting features are concatenated and refined using a Multi-scale Efficient Channel Attention (MSECA) module, which models channel dependencies at multiple scales and adaptively emphasizes informative features. Subsequently, a lightweight Gesture Modeling Network (GMN) aggregates temporal information hierarchically across multiple feature scales, capturing long-range gesture dependencies without relying on computationally expensive recurrent or attention-based sequence models \cite{altmann2019learning,vaswani2017attention}. An ArcFace-based angular-margin metric learning objective \cite{deng2019arcface} further encourages intra-class compactness and inter-class separation, improving the discriminability of the learned gesture representations.
\par
The proposed architecture is guided by three complementary design considerations: exploiting complementary motion and spatial-orientation representations, reducing computational complexity through efficient convolutional operations, and capturing temporal dependencies across multiple scales. Together, these considerations aim to balance recognition performance and model efficiency for practical radar-based gesture interfaces.
The main contributions of this work are summarized as follows:
\begin{itemize}
    \item 
   We propose L-FRADNet, a dual-stream architecture that jointly learns complementary spatial and motion representations from RAI and RDI sequences, respectively. An ArcFace-based metric learning objective is incorporated to enforce angular margins between gesture classes, facilitating the learning of more discriminative gesture representations.
    \item 
    We employ channel tensorization and depthwise separable $(2+1)$D convolutions within domain-specific 3D-CNN backbones to reduce model complexity while retaining spatio-temporal feature extraction capabilities. 
    \item 
    We introduce MSECA, a lightweight channel-attention mechanism that captures cross-channel interactions at multiple scales to selectively enhance informative fused features.
    \item 
    We develop GMN, a lightweight temporal modeling architecture that aggregates gesture information across multiple feature scales to efficiently capture long-range temporal dependencies.
    \item 
  We extensively evaluate the proposed framework on the Soli and TinyRadar benchmark datasets using conventional training–testing, cross-user, cross-session, and cross-radar protocols. We further assess its robustness under receiver-occlusion conditions to examine its generalization across different sensing configurations
\end{itemize}

The proposed fusion architecture achieves superior recognition performance compared with its single-representation variants and evaluated fusion-based alternatives, while requiring only 1.40 million parameters (16.50 MB), representing up to a 97\% reduction in model size relative to high-capacity alternatives.

The remainder of this paper is organized as follows. Section~II reviews existing radar-based hand gesture recognition and feature fusion approaches. Section~III presents the proposed L-FRADNet architecture, followed by the description of the data sets in Section~IV. Section~V discusses the experimental results and ablation studies, and Section~VI concludes the paper.

\begin{figure*}[htb!]
\small
\centering
\includegraphics[width=1\linewidth]{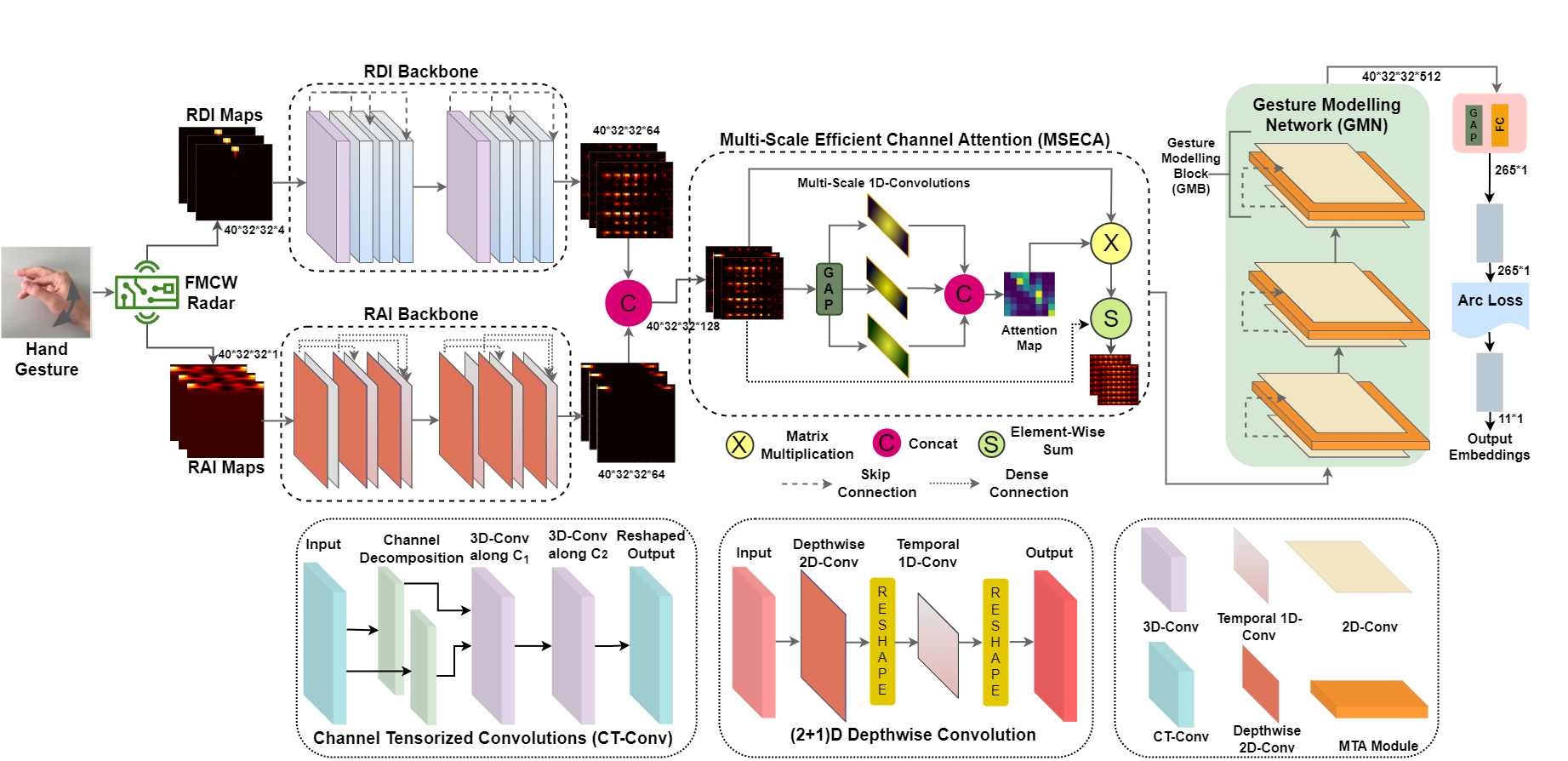} %
\caption{Overall architecture of the proposed L-FRADNet for hand gesture recognition, comprising separate RDI and RAI backbones for extracting motion and spatial features, respectively. The extracted features are fused and recalibrated by the Multi-Scale Efficient Channel Attention (MSECA) module, while the Gesture Modeling Network (GMN) captures long-range temporal dependencies in the fused representation.}
\label{fig:ac}
\end{figure*}

\section{Literature Review}

Millimeter-wave FMCW radar enables contactless hand gesture recognition for intuitive human--computer interaction \cite{wang2016interacting}. However, conventional Range--Doppler Images (RDIs) provide limited spatial-orientation information, making fine-grained gestures difficult to distinguish \cite{xia2020multidimensional,zhang2018latern}. Although incorporating Range--Angle Images (RAIs) offers complementary spatial information \cite{yu2020mmwave}, exploiting such representations while maintaining computational efficiency remains challenging, particularly for resource-constrained devices \cite{scherer2021tinyradarnn,jaswal2021range}. Existing approaches can broadly be categorized into single-modality recognition and feature-fusion-based recognition, as discussed below.

\subsection{Single-Modality Hand Gesture Recognition}

Radar-based hand gesture recognition has evolved from handcrafted features, including Doppler envelopes, Histogram of Oriented Gradients (HOG), and Principal Component Analysis (PCA) \cite{lien2016soli,amin2019hand}, to deep learning-based spatial and temporal representation learning. CNNs \cite{wang2019ts,zhang2019u}, recurrent networks such as Long Short-Term Memory (LSTM) \cite{altmann2019learning}, and 3D CNNs \cite{berenguer2019gesturevlad,hazra2019short} have progressively improved gesture characterization. Transformer-based \cite{vaswani2017attention} and hybrid architectures \cite{jaswal2021range, jin2024gesture, kurtouglu2025human} further enhance feature modeling but often incur considerable computational overhead. To address deployment constraints, lightweight radar recognition approaches employ 1D time-series representations \cite{kim2025lightweight}, whereas trajectory-continuity-based clutter removal improves signal fidelity \cite{kashiwagi2025selective}. Recent efforts also explored physics-informed synthetic data generation \cite{tang2025advancing} and trajectory-aware graph encoders \cite{eom2025gesture}. Nevertheless, single-representation approaches remain limited by the ambiguity of overlapping gesture signatures, motivating the exploitation of complementary spatial and motion information \cite{yi2025m2fm, wang2026location}.

\subsection{Multi-Modality Hand Gesture Fusion}

Recent research has explored feature fusion to overcome the limitations of isolated radar representations. RADRadar reconstructs a latent Range-Angle-Doppler feature space from 2D projections and employs feature similarity learning to capture inter-view correlations \cite{qiao2025radradar}. Similarly, CMDN integrates range-Doppler, range-angle, and fractional-spectrum representations for continuous activity recognition \cite{feng2025cmdn}. Beyond radar representation fusion, cross-sensor approaches combine mmWave radar and visual information \cite{yi2025m2fm}, while other strategies aggregate radar profiles into unified RGB representations \cite{uzen2026rgb}.
Despite their enhanced representational capacity, such approaches can introduce substantial computational overhead. Conversely, lightweight fusion strategies may inadequately prioritize discriminative information across feature channels \cite{kim2025lightweight}. This highlights the need for an architecture that exploits complementary radar representations while efficiently modeling channel interactions and temporal dependencies. Motivated by this requirement, we propose the \textbf{Lightweight Fused Range-Angle-Doppler Network (L-FRADNet)}, which integrates lightweight domain-specific backbones, multi-scale channel attention, and hierarchical temporal modeling for discriminative and computationally efficient radar-based gesture recognition.

\section{Methodology}
Accurate gesture recognition requires the spatial orientation of the hand, because micro-motions of the fingers produce little variation in velocity and distance. At the same time, the evolution of velocity and distance over time carries the information needed to distinguish gestures with coarser motion patterns. It is therefore necessary to fuse spatial-orientation features (RAI) with the velocity--distance profile (RDI). Long-term dependencies in the gesture sequence must also be captured, since micro-gestures look alike over short temporal windows and become distinguishable only over longer ones. To meet these requirements, we propose L-FRADNet, a lightweight network that performs feature fusion and captures long-term dependencies. L-FRADNet (Fig.~\ref{fig:ac}) has four main components: (i) lightweight RDI and RAI backbones, (ii) the MSECA module for feature enrichment, (iii) the GMN for temporal context, and (iv) an angular metric learning framework. Each component is described in the following subsections, and \addtxt{Table S1 in the supplementary material} lists the architectural details.

\subsection{Signal Representation}
An RDI sequence $\mathbf{X}_{RDI} \in \mathbb{R}^{T \times H \times W \times C}$ describes, over $T$ frames, the reflected energy as a function of range and Doppler, with one channel per receive antenna. The corresponding RAI sequence is derived from it: $\mathbf{X}_{RDI}$ is zero-padded along the antenna (channel) dimension, a 3D-FFT is applied, and the result is summed along the Doppler axis. This yields $\mathbf{X}_{RAI} \in \mathbb{R}^{T \times H \times W \times 1}$, where each frame maps the reflected energy over range and angle:
\begin{equation}
    \mathbf{X}_{RAI} = g\big(\mathcal{F}_{3D}(\mathcal{P}(\mathbf{X}_{RDI}))\big)
\end{equation}
where $\mathcal{P}(\cdot)$ denotes zero-padding along the channel dimension, $\mathcal{F}_{3D}(\cdot)$ the 3D-FFT, and $g(\cdot)$ summation along the Doppler axis.

\subsection{Backbone Networks}

L-FRADNet comprises two 3D backbone networks (Fig.~\ref{fig:ac}), one for RDI sequences and one for RAI sequences. Both are lightweight and tailored to their input domain, which supports the flow of spatio-temporal information through the network.

\subsubsection{RDI Backbone Network}
\label{sec:rdi_backbone}

The Range-Doppler inputs ($X_{RDI}$) encapsulate complex motion dynamics, characterizing the temporal evolution of target velocity (Doppler) and radial distance (Range) \cite{lien2016soli}. Robust feature comprehension necessitates the joint learning of representations across these range, Doppler, and temporal axes \cite{xia2020multidimensional, jaswal2021range}. While volumetric 3D convolutions are theoretically ideal for such extraction \cite{hazra2019short, wang2019ts}, they often incur prohibitive computational costs and high parametric overhead. To resolve the trade-off between representational capacity and model complexity, we construct the RDI Backbone using residually connected, lightweight Channel Tensorization (CT) convolutions, drawing inspiration from efficient architectural designs for embedded radar applications \cite{scherer2021tinyradarnn}.

\paragraph{Channel Tensorization (CT) Formulation}
The central building block of this backbone is the CT-Conv mechanism \cite{li2021ctnet}, which factorizes the high-dimensional channel space into lower-dimensional subspaces to reduce redundancy. Unlike standard convolutions that treat the channel dimension $C$ as a monolithic block, we decompose it into factors $C_1$ and $C_2$. This decomposition is determined logarithmically to ensure optimal subspace allocation:
\begin{equation}
    K = \lfloor \log_2(C) \rfloor, \quad C_1 = 2^{\lfloor K/2 \rfloor}, \quad C_2 = 2^{K - \lfloor K/2 \rfloor}
\end{equation}
where $C = C_1 \times C_2$. Let the input tensor be denoted as $\mathbf{X} \in \mathbb{R}^{T \times H \times W \times C}$. The CT operation replaces a dense 3D kernel with a cascaded transformation over the factorized dimensions. The input is first logically reshaped to expose the tensor structure $\tilde{\mathbf{X}} \in \mathbb{R}^{T \times H \times W \times C_1 \times C_2}$. Feature learning is then performed sequentially via sub-kernels $\mathcal{W}_{C1}$ and $\mathcal{W}_{C2}$. To preserve the magnitude of features in the intermediate subspace, the first transformation is linear, whereas non-linearity is introduced in the second stage:
\begin{equation}
    \mathbf{X}_{mid} = \mathcal{W}_{C1} \ast \tilde{\mathbf{X}}
\end{equation}
\begin{equation}
    \mathbf{Y} = \mathcal{R} \left( \phi \left( \mathcal{W}_{C2} \ast \mathbf{X}_{mid} \right) \right)
\label{eq:ct_operation}
\end{equation}
Here, $\ast$ denotes the 3D convolution operation performed over the respective sub-dimensions, $\phi(\cdot)$ is the ReLU activation function, and $\mathcal{R}$ represents the reshaping operator that restores the tensor to $\mathbb{R}^{T \times H \times W \times C}$.

\paragraph{Interleaved Residual Connectivity}
The RDI Backbone comprises two cascaded RDI-Blocks, each containing a sequence of three CT-Conv layers. To mitigate the vanishing gradient problem and enhance feature propagation, we use an interleaved residual topology rather than a standard single-skip connection. Specifically, the input to the block is added to the output of the second CT layer, while the output of the first CT layer is added to the output of the third CT layer. This gives two overlapping identity paths through the block:
\begin{equation}
    \mathbf{x}_{2} = \mathcal{F}_2(\mathcal{F}_1(\mathbf{x}_{in})) + \mathbf{x}_{in}
\end{equation}
\begin{equation}
    \mathbf{x}_{out} = \mathcal{F}_3(\mathbf{x}_{2}) + \mathcal{F}_1(\mathbf{x}_{in})
\end{equation}
where $\mathcal{F}_i$ represents the $i$-th CT layer in the sequence, and $\mathbf{x}_{in}$ is the output of the $1 \times 1 \times 1$ projection convolution that precedes each block. Consistent with the parallel RAI backbone, the first RDI block utilizes $32$ filters, while the second utilizes $64$ filters, ensuring a balanced feature hierarchy across the network branches.

\paragraph{Architectural Implementation}
The RDI backbone is designed to keep the parameter count low. It consists of two RDI-Blocks with $3 \times 3 \times 3$ kernels that operate jointly over range, Doppler, and time. Replacing standard 3D convolutions with CT-Conv reduces the number of parameters, which lowers the computational cost and the risk of overfitting. The first block uses $32$ channels to extract low-level motion patterns, and the second uses $64$ channels to capture more complex movements. The interleaved residual connections provide a direct path for earlier features to reach later layers, which preserves velocity information that could otherwise be lost during channel factorization.

\begin{figure}[htbp]
    \centering
    \includegraphics[width=0.9\linewidth]{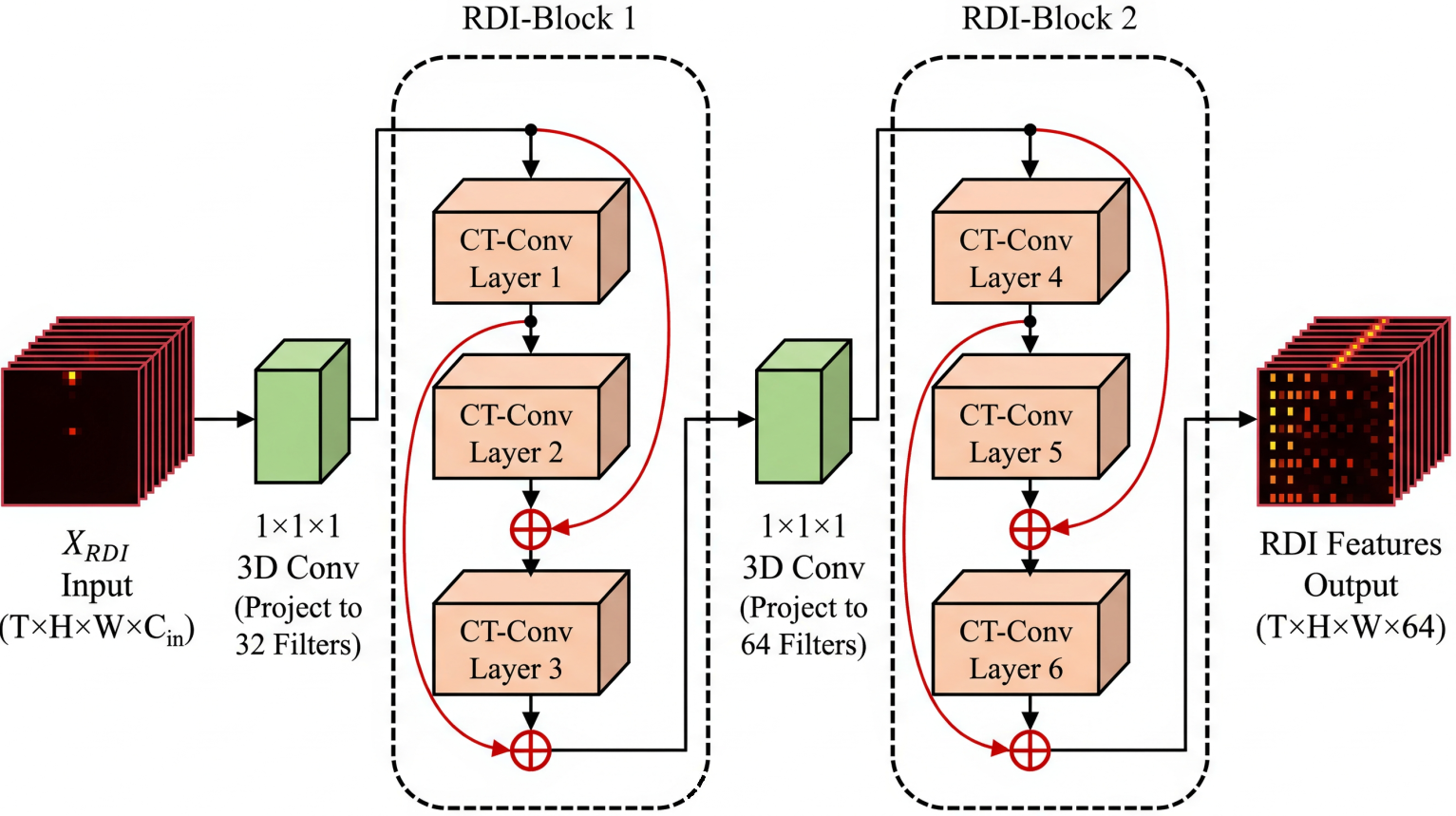}
    \caption{Architecture of the RDI backbone network, comprising two cascaded RDI blocks with 3-D Channel Tensorization (CT) convolutions and interleaved residual connections for extracting range–Doppler–temporal features.}
    \label{fig:rdi_backbone}
\end{figure}

\FloatBarrier
\subsubsection{RAI Backbone Network}
\label{sec:rai_backbone}
The RAI backbone utilizes a Depthwise-Dense $(2+1)$D structure to extract spatio-temporal features from sparse radar sequences. To meet the constraints of edge-radar processing, the architecture consists of two cascaded blocks that maximize feature reuse through dense connectivity. By factorizing convolutions into decoupled spatial and temporal operations, the model effectively captures micro-Doppler signatures and gesture kinematics. This approach significantly reduces the parameter count compared to traditional 3D kernels while maintaining the ability to discern subtle motion patterns.

\paragraph{Depthwise $(2+1)$D Convolution Formulation}
Standard 3D convolutions are computationally expensive due to the simultaneous processing of spatial and temporal dimensions, resulting in a parameter complexity of $\mathcal{O}(k_t \cdot k_s^2 \cdot C_{in} \cdot C_{out})$. We mitigate this by adopting a $(2+1)$D decomposition strategy, further optimized by replacing standard spatial convolutions with depthwise convolutions.

Let $\mathbf{X} \in \mathbb{R}^{T \times H \times W \times C}$ denote the input feature volume, where $T, H, W, C$ represent frames, height, width, and channels, respectively. We factorize the 3D convolution kernel into two sequential operations: (1) a spatial 2D depthwise convolution (operating on each channel independently per frame), and (2) a temporal 1D convolution.

Mathematically, the transformation $\mathcal{F}$ of a single Depthwise $(2+1)$D layer transforming input $\mathbf{X}$ to output $\mathbf{Y}$ is expressed as:
\begin{equation}
\mathbf{Y} = \sigma\left( \mathcal{W}_{temp} \ast \left( \mathcal{W}_{depth}^{s} \ast \mathbf{X} \right) \right)
\label{eq:depthwise_2plus1}
\end{equation}
where $\ast$ denotes the convolution operation. Here, $\mathcal{W}_{depth}^{s}$ represents the depthwise spatial kernel ($1 \times k \times k$), and $\mathcal{W}_{temp}$ represents the temporal kernel ($k_t \times 1 \times 1$). $\sigma(\cdot)$ denotes the non-linear activation function (ReLU). This factorization significantly reduces computational complexity and prevents overfitting on sparse radar data by enforcing a structural regularization on the learned filters.
\begin{figure}[htbp]
    \centering
    \includegraphics[width=0.9\linewidth]{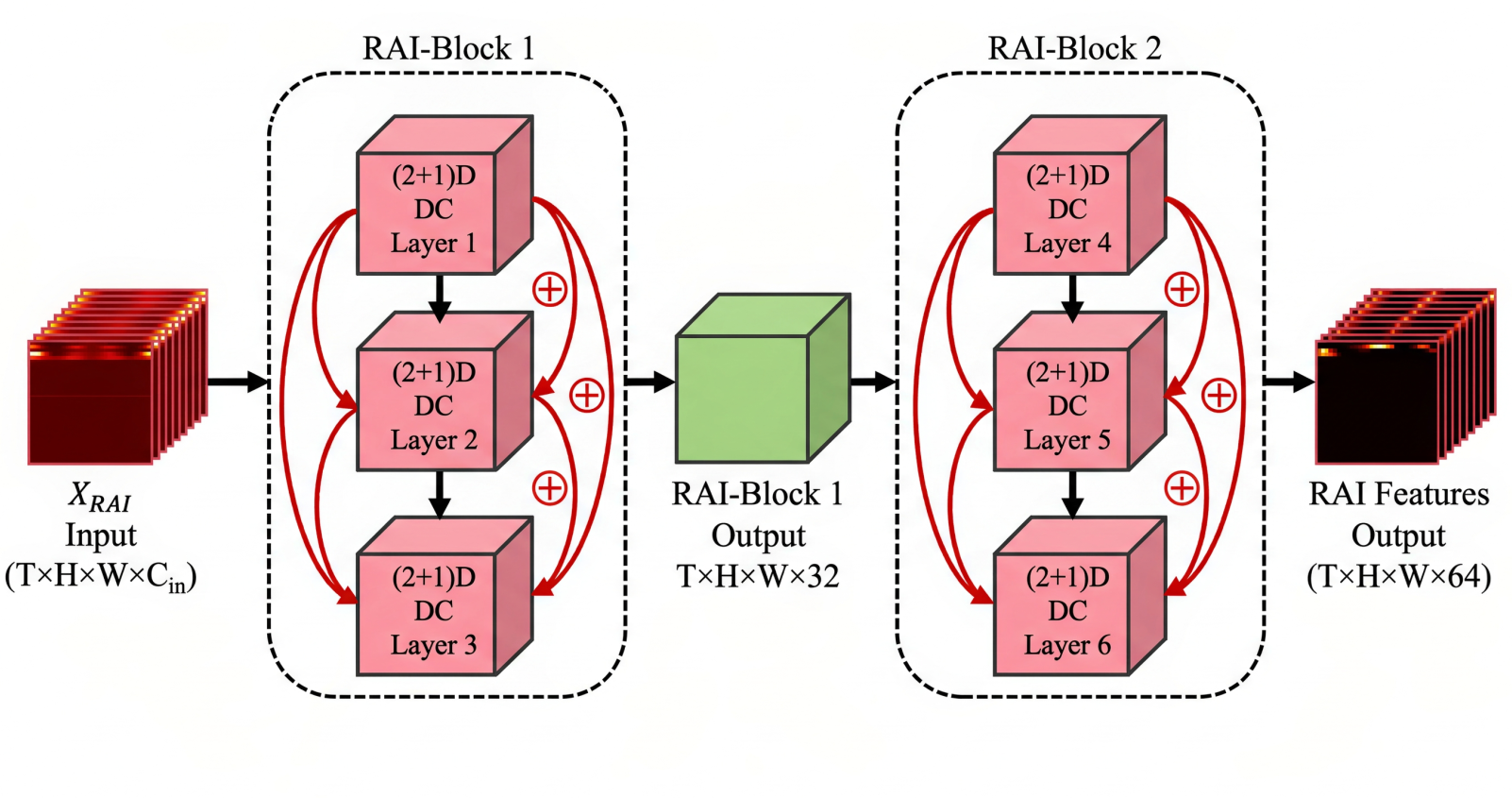}
    \caption{Architecture of the RAI backbone network, comprising two cascaded Depthwise-Dense \((2+1)\)D convolutional blocks with dense connectivity for extracting range–angle–temporal features. The symbol \(\oplus\) denotes channel-wise concatenation (Eq.~\ref{eq:dense_connectivity}).}
    \label{fig:rai_backbone}
\end{figure}

\paragraph{Dense Connectivity and Feature Reuse}
To enhance the representational capacity of the model without explicitly increasing depth, we employ a dense connectivity pattern within each block. Each Depthwise-Dense block consists of $L=3$ densely connected layers. The first layer receives the block input $\mathbf{x}_0$ and produces $\mathbf{x}_1 = \mathcal{H}_1(\mathbf{x}_0)$; each subsequent layer receives the concatenation of the feature maps produced by all preceding layers in the block:
\begin{equation}
\mathbf{x}_\ell = \mathcal{H}_\ell \left( [\mathbf{x}_1, \dots, \mathbf{x}_{\ell-1}] \right), \quad \ell = 2, 3
\label{eq:dense_connectivity}
\end{equation}
where $[\cdot]$ represents channel-wise concatenation, and $\mathcal{H}_\ell(\cdot)$ represents the composite function of the $\ell$-th Depthwise $(2+1)$D convolution defined in Eq. \ref{eq:depthwise_2plus1}. This dense architecture facilitates implicit deep supervision and improved gradient flow, effectively mitigating the vanishing gradient problem. Crucially for radar signal processing, this connectivity ensures that low-level features containing raw Doppler and range information are preserved and propagated to deeper layers, fusing them with high-level abstract features for robust classification.
\paragraph{Architecture Implementation}
The architectural instantiation of the Dense-Depthwise $(2+1)$D convolution block is detailed in Fig.~\ref{fig:rai_backbone}. The backbone accepts a 4D tensor of shape $(40 \times 32 \times 32 \times 1)$, representing the raw RAI sequence over 40 temporal frames. To align the feature hierarchy with the parallel RDI branch, the first Depthwise-Dense Block (RAI Block 1) employs a filter growth rate of $32$, while the subsequent block (RAI Block 2) expands this capacity to $64$ filters. We strictly enforce a kernel size of $(3 \times 3 \times 3)$ with zero-padding to preserve the spatio-temporal resolution throughout the feature extraction process.

To mitigate overfitting, we apply an L2 regularization penalty ($\lambda = 10^{-5}$) to all kernel weights. Through dense connectivity, the final block produces a rich feature volume of $\mathbb{R}^{40 \times 32 \times 32 \times 64}$, which is subsequently concatenated with the RDI stream for multi-domain fusion.

\subsubsection{Multi-scale Efficient Channel Attention (MSECA)}
Concatenating the RDI and RAI features yields a $128$-channel tensor whose two halves differ in physical meaning: the RDI channels encode radial velocity and range (\emph{how} the hand moves), whereas the RAI channels encode angular position (\emph{where} it moves). Plain concatenation weights all channels equally, so the sparse cues of micro-gestures such as Pinch Index and Finger Rub, which are concentrated in a few channels, are easily masked by stronger but less informative responses and by clutter. MSECA enriches the concatenated features by adaptively re-weighting their channels before temporal modeling.

Informative channel dependencies arise at different ranges: between neighbouring channels of one stream, among channel groups within a stream, and across the two streams. Similarly, micro-gestures activate only a few channels, whereas coarse gestures such as swipes activate many. A single fixed-size kernel, as in ECA~\cite{wang2020eca}, cannot capture both cases. MSECA therefore pools the input $\mathbf{X}_{in} \in \mathbb{R}^{T \times H \times W \times C}$ ($C=128$) into a descriptor $\mathbf{z} = \text{GAP}(\mathbf{X}_{in}) \in \mathbb{R}^{C \times 1}$ by 3D global average pooling and applies three parallel 1D convolutions with kernel sizes $\{k, k^2, k^3\}$, $k=3$, giving receptive fields of $3$, $9$, and $27$ channels. Their outputs, each in $\mathbb{R}^{C \times 1}$, are concatenated column-wise to form the multi-channel feature matrix $\mathbf{X} \in \mathbb{R}^{C \times 3}$:
\begin{equation}
    \mathbf{X} = \big[\, \text{Conv1D}_{k}(\mathbf{z}),\ \text{Conv1D}_{k^2}(\mathbf{z}),\ \text{Conv1D}_{k^3}(\mathbf{z}) \,\big]
\end{equation}
\begin{figure*}[htb!]
\small
\centering
\includegraphics[width=0.9\linewidth]{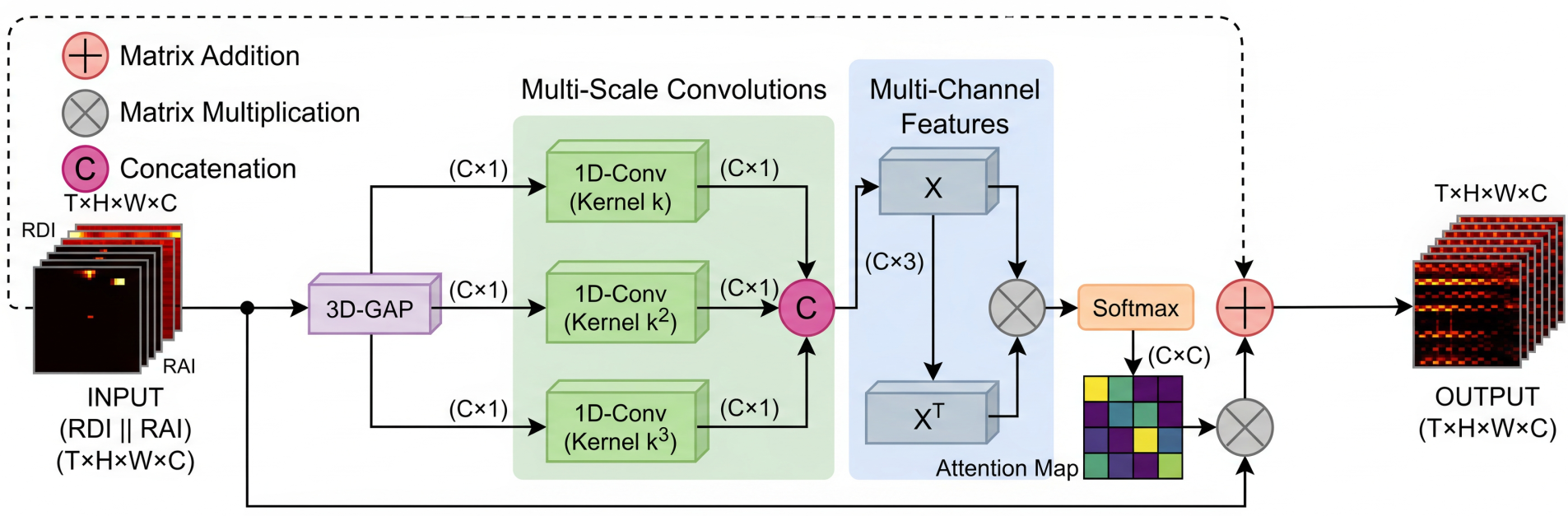} %
\caption{Illustration of the MSECA module. The fused RDI–RAI features are first subjected to 3D global average pooling. Parallel multi-scale 1D convolutions process the resulting channel descriptor, and their outputs are aggregated to construct a \(C \times C\) channel-attention map. The attention map recalibrates the input features, followed by a residual connection. The symbol \(\|\) denotes channel-wise concatenation of the RDI and RAI features.}
\label{fig:eca}
\end{figure*}

To model global inter-channel affinities, we move beyond first-order scaling vectors and project $\mathbf{X}$ into a second-order interaction space via the matrix multiplication of $\mathbf{X}$ and $\mathbf{X}^\top$. We then apply a row-wise Softmax to generate a dense affinity matrix $\mathbf{A} \in \mathbb{R}^{C \times C}$. Unlike simple scalar gating, this matrix encodes a probability distribution where each element $a_{ij}$ represents the contextual support channel $j$ provides to channel $i$:
\begin{equation}
    \mathbf{A} = \text{Softmax}(\mathbf{X} \mathbf{X}^\top) \in \mathbb{R}^{C \times C}
\end{equation}
Finally, the input is reshaped to a matrix representation $\hat{\mathbf{X}}_{in}$ $\in \mathbb{R}^{(T \cdot H \cdot W) \times C}$ to facilitate explicit matrix multiplication with $\mathbf{A}$, rather than simple element-wise broadcasting. A residual connection preserves backbone-learned contexts:
\begin{equation}
    \mathbf{Y}_{out} = \text{Reshape}(\hat{\mathbf{X}}_{in} \cdot \mathbf{A}) \oplus \mathbf{X}_{in}
\end{equation}
Mathematically, this operation projects the input feature vectors onto the principal axes defined by the attention map $\mathbf{A}$, effectively performing a learnable, dynamic subspace alignment. This ensures that the network adaptively enhances the signal-to-noise ratio of relevant kinematic features—such as micro-Doppler signatures in RDI—while filtering out background clutter present in the spatial RAI stream, optimizing the representation before it enters the global motion modeling stage.
\subsubsection{Gesture Modeling Network}

\begin{figure}[htb!]
\small
\centering
\includegraphics[width=1\linewidth]{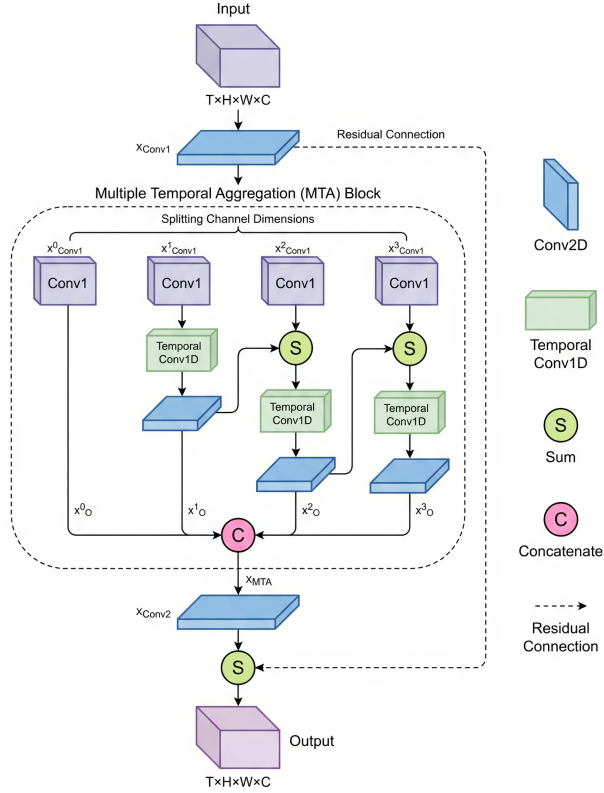} %
\caption{Gesture Modeling Block (GMB): an MTA block, placed between two $1 \times 1$ Conv2D layers joined by a residual connection, splits the features into four channel groups and aggregates temporal context hierarchically across them.}
\label{fig:gmn}
\end{figure}

Hand gestures are inherently sequential, and their discrimination often depends on how motion and spatial-orientation features evolve over time. For instance, Slow Swipe and Fast Swipe differ in temporal motion patterns, whereas Palm Tilt and Swipe exhibit differences in the temporal evolution of spatial-orientation features. Capturing such dependencies is particularly challenging in sparse radar representations. Although Transformers \cite{jaswal2021range,vaswani2017attention} and LSTMs \cite{hochreiter1997long,wang2016interacting,altmann2019learning} offer effective temporal modeling, their computational requirements or sequential processing can limit their suitability for edge-based radar HGR. Moreover, temporal modeling must preserve the spatial structure of the fused RDI and RAI features. To address these requirements, we propose the Gesture Modeling Network (GMN), a lightweight, fully convolutional architecture that hierarchically aggregates temporal and spatial information. GMN comprises three cascaded Gesture Modeling Blocks (GMBs), each consisting of two Conv2D layers connected through a residual path, with a Multiple Temporal Aggregation (MTA) block between them (Fig.~\ref{fig:gmn}). The complete GMN requires only $0.40$M parameters.

Given fused features $X\in\mathbb{R}^{T\times H\times W\times C}$, the first Conv2D layer jointly processes the RDI and RAI features, producing $X_{\mathrm{Conv1}}$ of the same spatio-temporal dimensions. The MTA block then partitions its channels into four equal groups, $X_{\mathrm{Conv1}}^i\in\mathbb{R}^{T\times H\times W\times C/4}$, $i\in\{0,1,2,3\}$. The first group is retained unchanged, while the remaining groups undergo sequential Conv1D and Conv2D operations. Conv1D captures temporal variations, whereas Conv2D models spatial relationships within the fused features. Importantly, each subsequent branch receives the output of the preceding branch through an additive connection, progressively expanding the receptive field and enriching the learned temporal context. The MTA operations are formulated as:

\begin{equation}
    X_o^0 = X_{\mathrm{Conv1}}^0
\end{equation}

\begin{equation}
    X_o^1 =
    \operatorname{Conv2D}
    \left(\operatorname{Conv1D}(X_{\mathrm{Conv1}}^1)\right)
\end{equation}

\begin{equation}
    X_o^i =
    \operatorname{Conv2D}
    \left(
    \operatorname{Conv1D}
    (X_{\mathrm{Conv1}}^i + X_o^{i-1})
    \right),
    \quad i\in\{2,3\}
\end{equation}

\begin{equation}
    X_{\mathrm{MTA}} =
    X_o^0 \,\|\, X_o^1 \,\|\, X_o^2 \,\|\, X_o^3
\end{equation}

where $\|$ denotes channel-wise concatenation, yielding
$X_{\mathrm{MTA}}\in\mathbb{R}^{T\times H\times W\times C}$.
Since each branch processes only one-quarter of the channels, this design reduces the parameter requirements while enabling progressive temporal and spatial feature aggregation.

The aggregated features are further refined by a second Conv2D layer, followed by a residual connection with the initial features:

\begin{equation}
    X_{\mathrm{Conv2}} =
    \operatorname{Conv2D}(X_{\mathrm{MTA}})
\end{equation}

\begin{equation}
    X_{\mathrm{GMN}} =
    X_{\mathrm{Conv2}} + X_{\mathrm{Conv1}}
\end{equation}

where $X_{\mathrm{GMN}}\in\mathbb{R}^{T\times H\times W\times C}$. GMN adopts a pyramidal configuration with three GMBs producing $128$, $256$, and $512$ channels, respectively. The two Conv2D layers in each GMB employ $1\times1$ kernels, while the Conv2D and Conv1D operations within MTA use $3\times3$ and $3$ kernels, respectively (Table S1 in the supplementary material). This hierarchical design progressively enriches the feature representation while maintaining a compact parameter footprint.

The final GMB output is passed through 3D global average pooling and fully connected layers for classification. To improve discrimination among micro-gestures with highly similar and sparse radar signatures, we employ ArcFace loss \cite{deng2019arcface}, which introduces an angular margin $m$ between feature embeddings and their corresponding class centers to encourage intra-class compactness and inter-class separation. In L-FRADNet, the margin is set to $0.3$ and $0.1$, with a scaling factor of $s=30$.

\textbf{Training and Hyper-parameter Choice.} The network is trained with the Adam optimizer at a learning rate of $1\text{e}-4$ for 1K iterations. Dropout with a rate of $0.2$ is applied between the FC layers to improve generalization. The batch size is fixed to $32$, split equally between training and test samples.

\begin{small}
\begin{table*}[ht]\tiny
\caption{Model complexity and classification accuracy (\%) using Soli and TinyRadar data sets for 50-50 Training and Testing evaluation.}
\label{tab:1a}
\begin{center}
\begin{tabular}{|l|c|c|c|c|c|c|c|c|c|c|c|c|c|c|}
\hline
Model & \begin{tabular}[c]{@{}c@{}}Parameters\\(in millions)\end{tabular} & \begin{tabular}[c]{@{}c@{}}Memory\\(in MB)\end{tabular} & \begin{tabular}[c]{@{}c@{}}Overall\\accuracy\end{tabular} & \begin{tabular}[c]{@{}c@{}}Pinch\\index\end{tabular} & \begin{tabular}[c]{@{}c@{}}Palm\\tilt\end{tabular} & \begin{tabular}[c]{@{}c@{}}Finger\\slide\end{tabular} & \begin{tabular}[c]{@{}c@{}}Pinch\\pinky\end{tabular} & \begin{tabular}[c]{@{}c@{}}Slow\\swipe\end{tabular} & \begin{tabular}[c]{@{}c@{}}Fast\\swipe\end{tabular} & Push &Pull & \begin{tabular}[c]{@{}c@{}}Finger\\rub\end{tabular} & Circle & \begin{tabular}[c]{@{}c@{}}Palm\\hold\end{tabular}\\ 
\hline 
\multicolumn{14}{|c|}{\textbf{Results on TinyRadar dataset}}
\\
\hline
L-FRADNet (RDI) & 1.32 & 15.44 & 85.23 & 66.26 & 95.89 & 77.17 & 64.09 & 89.91& 89.81 & 98.86 & 96.02 & 76.04 & 95.26 & 91.76 \\ 
\hline
L-FRADNet (RAI)& 1.37 & 16.07 & 84.37 & 71.37 & 92.69 & 78.54 & 69.73 & 79.18 & 90.23 & 92.68 & 92.04 & 81.54 & 93.91 & 88.79\\ 
\hline
L-FRADNet (Fusion) & 1.40 & 16.50 & 87.97 & 71.78 & 96.80 & 81.51 & 70.77 & 89.48 & 94.90 & 98.40 & 96.24 & 76.68 & 96.61 & 95.42\\ 
\hline
\multicolumn{14}{|c|}{\textbf{Results on Soli dataset}}
\\
\hline
L-FRADNet (RDI) & 1.32 & 15.44 & 96.92 & 97.58 & 100.00 & 91.13 & 93.55 & 95.77& 100.00 & 98.39 & 98.39& 97.58 & 100.00 & 93.55 \\ 
\hline
L-FRADNet (RAI)& 1.37 & 16.07 & 87.02 & 69.35 & 98.39 & 72.58 & 79.84 & 95.16 & 95.97 & 84.68 & 77.42 & 98.39 & 98.39 & 87.10\\ 
\hline
L-FRADNet (Fusion) & 1.40 & 16.50 & 97.28 & 96.77 & 100.00 & 90.32 & 93.55 & 96.77 & 100.00 & 99.19 & 99.19 & 100.00 & 99.19 & 95.16\\ 
\hline
Soli~\cite{wang2016interacting} & -- & 689 & 87.17 & 67.72 & 71.09 & 77.78 & 94.48 & 84.84 & 98.45 & 98.63 & 88.89 & 94.85 & 89.56 & 92.63\\ 
\hline
GVLAD~\cite{berenguer2019gesturevlad} & 1.2 & -- & 98.24 & 91.12 & 99.19 & 99.19 & 95.96 & 100.00 & 100.00 & 100.00 & 100.00 & 100.00 & 100.00 & 95.16\\ 
\hline
Res3DTENet~\cite{jaswal2021range} & 10.07 & 130 & 96.99 & 96.77 & 99.19 & 91.13 & 91.94 & 100 & 100 & 100 & 96.77 & 100.00 & 99.19 & 91.94\\ 
\hline
HandNet~\cite{wang2022low} & 0.07 & 0.92 & 91.99 & 82.80 & 94.45 & 81.27 & 75.42 & 94.26 & 99.32 & 98.22 & 94.05 & 94.40 & 96.71 & 91.35\\
\hline
\end{tabular} 
\end{center}
\end{table*}
\end{small}

\section{Datasets}
We evaluate L-FRADNet on two public benchmarks of dynamic hand gestures: Soli and TinyRadar. They were recorded with different radar sensors and differ in the number of receive antennas and in output dimensions, so together they test how well the model generalizes.

\textbf{Soli dataset.\footnote{https://github.com/simonwsw/deep-soli}} Soli \cite{wang2016interacting} was the first publicly available dataset of dynamic hand gestures. It contains $2750$ range--Doppler sequences of $11$ gestures performed by $10$ users, plus another $2750$ sequences from a single subject recorded over multiple sessions. The radar has $4$ receive antennas (channels $0$--$3$), each producing a $32\times 32$ range--Doppler map per frame. We use the first $40$ frames of each sequence.

\textbf{TinyRadar dataset.\footnote{https://tinyradar.ethz.ch/}} TinyRadar \cite{scherer2021tinyradarnn} covers the same gestures as Soli and is released in two subsets, with $5$ and $11$ gestures. The $11$-gesture subset was collected from $26$ individuals over $45$ sessions: $20$ sessions from one person and one session from each of the other $25$. Each gesture is recorded for 3 seconds at $5$ fps. Unlike Soli, the sensor has $2$ receive antennas, and each one gives range--frequency--Doppler maps of size $492 \times 32$.

\begin{figure*}
    \centering
    \subfloat[\centering Fusion (Soli)]{{\includegraphics[width=6cm]{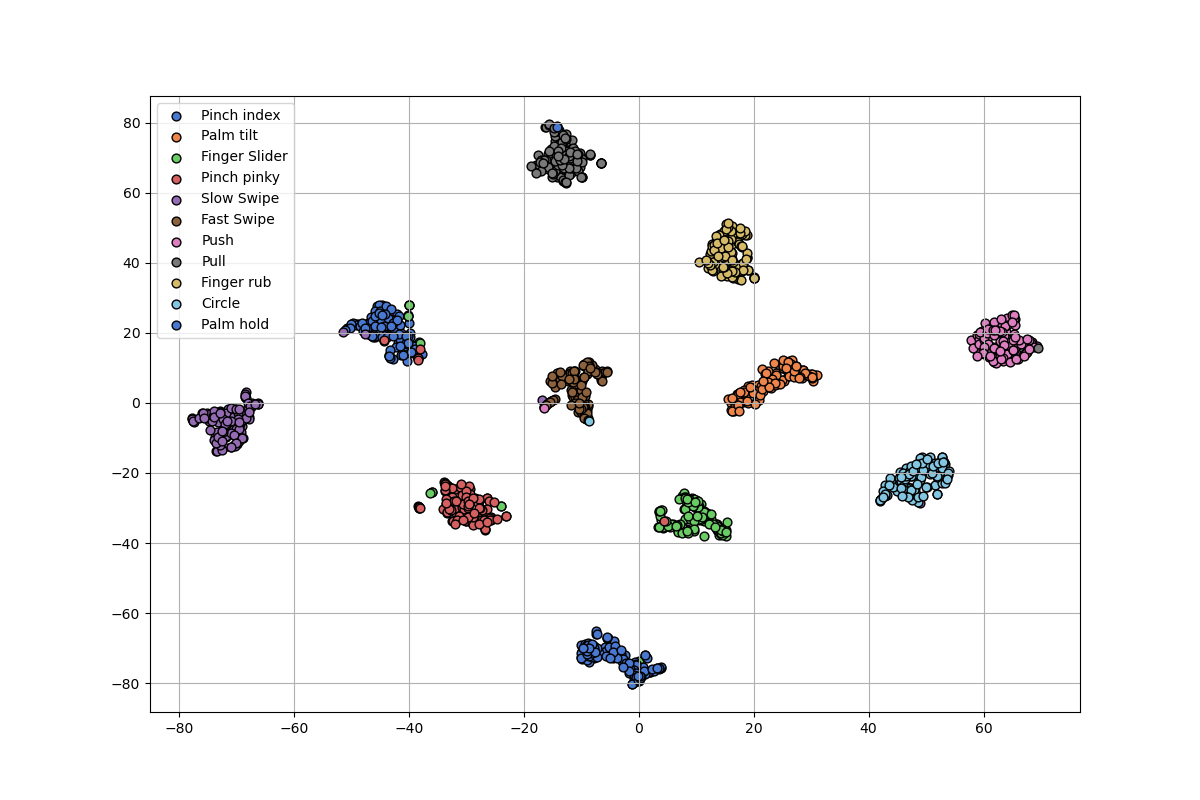}}}%
    \hfill
    \subfloat[\centering RAI (Soli)]{{\includegraphics[width=6cm]{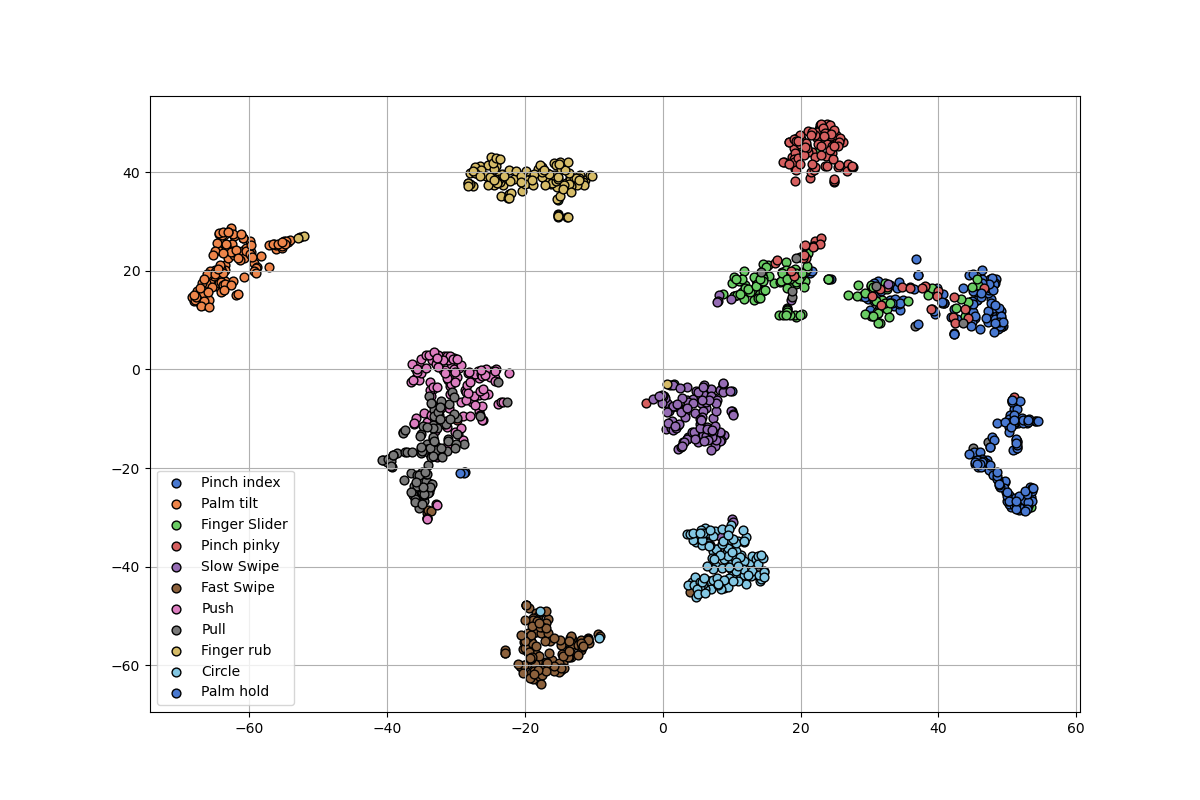} }}%
    \hfill
    \subfloat[\centering RDI (Soli)]{{\includegraphics[width=6cm]{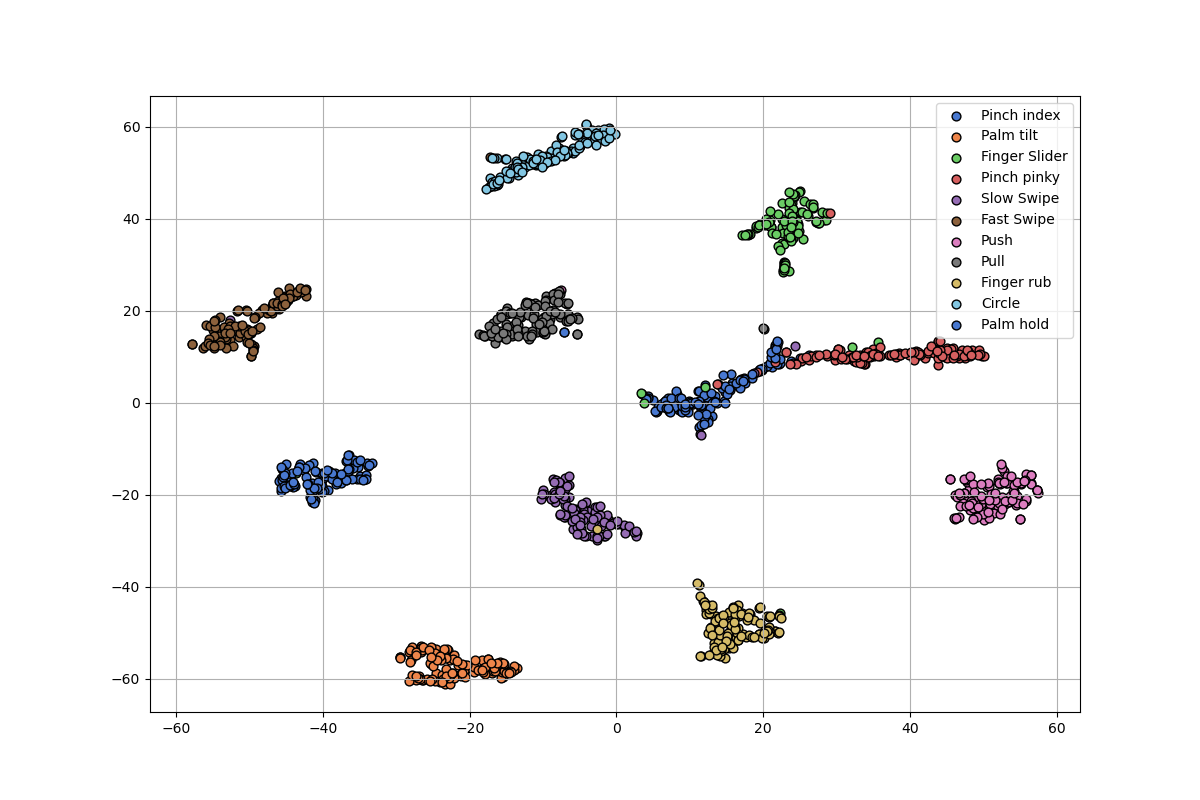}}}%
        \\
    \subfloat[\centering Fusion (TinyRadar)]{{\includegraphics[width=6cm]{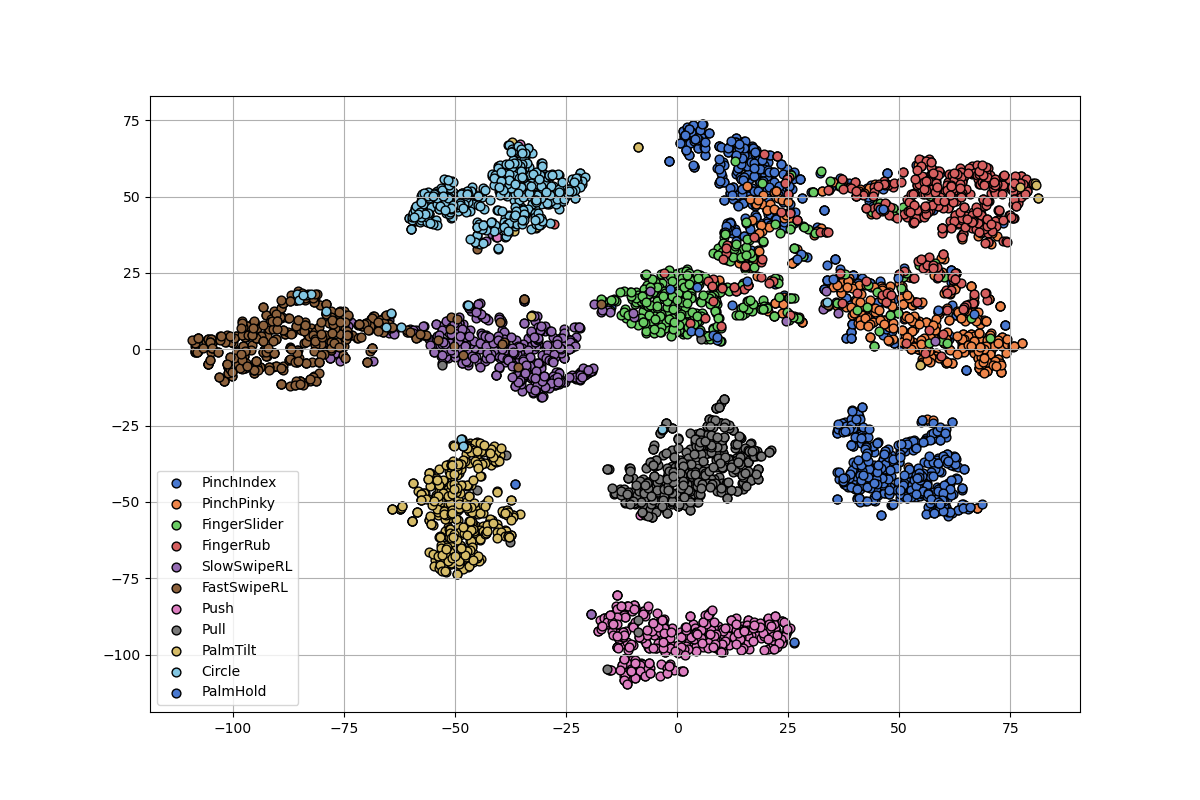}}}%
    \hfill
    \subfloat[\centering RAI (TinyRadar)]{{\includegraphics[width=6cm]{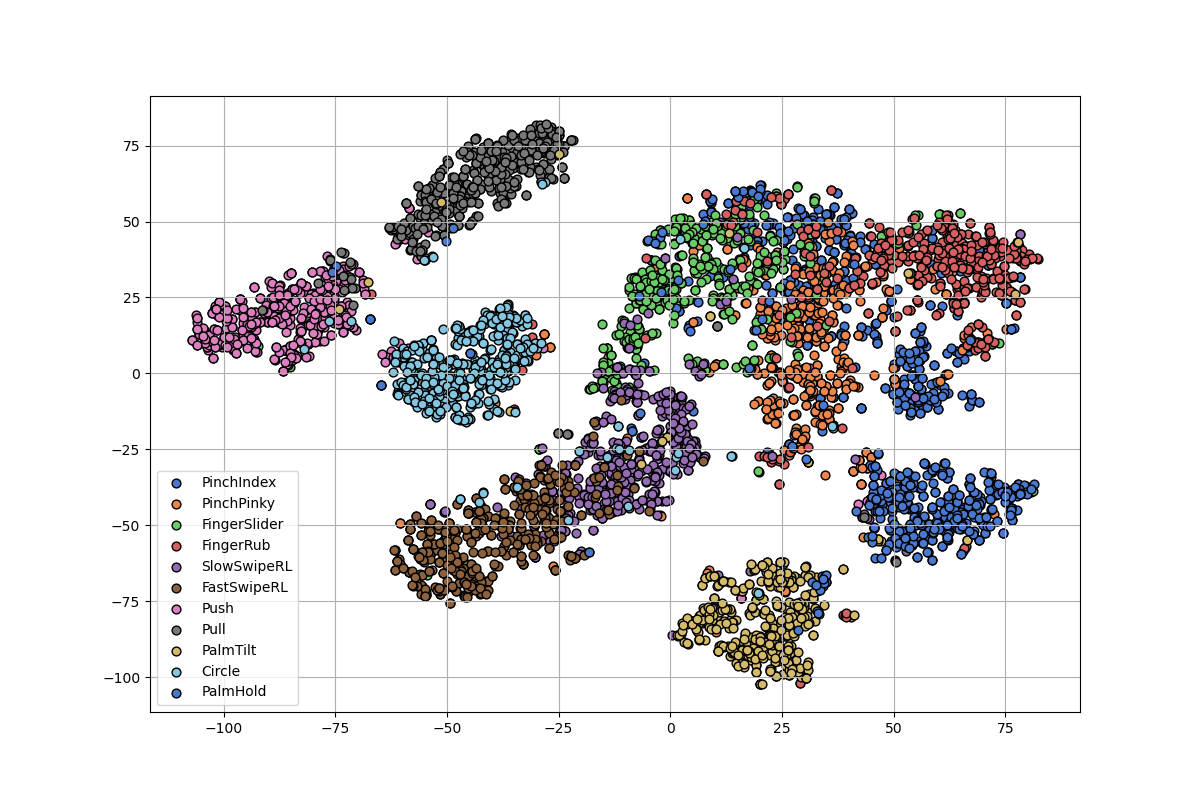} }}%
    \hfill
    \subfloat[\centering RDI (TinyRadar)]{{\includegraphics[width=6cm]{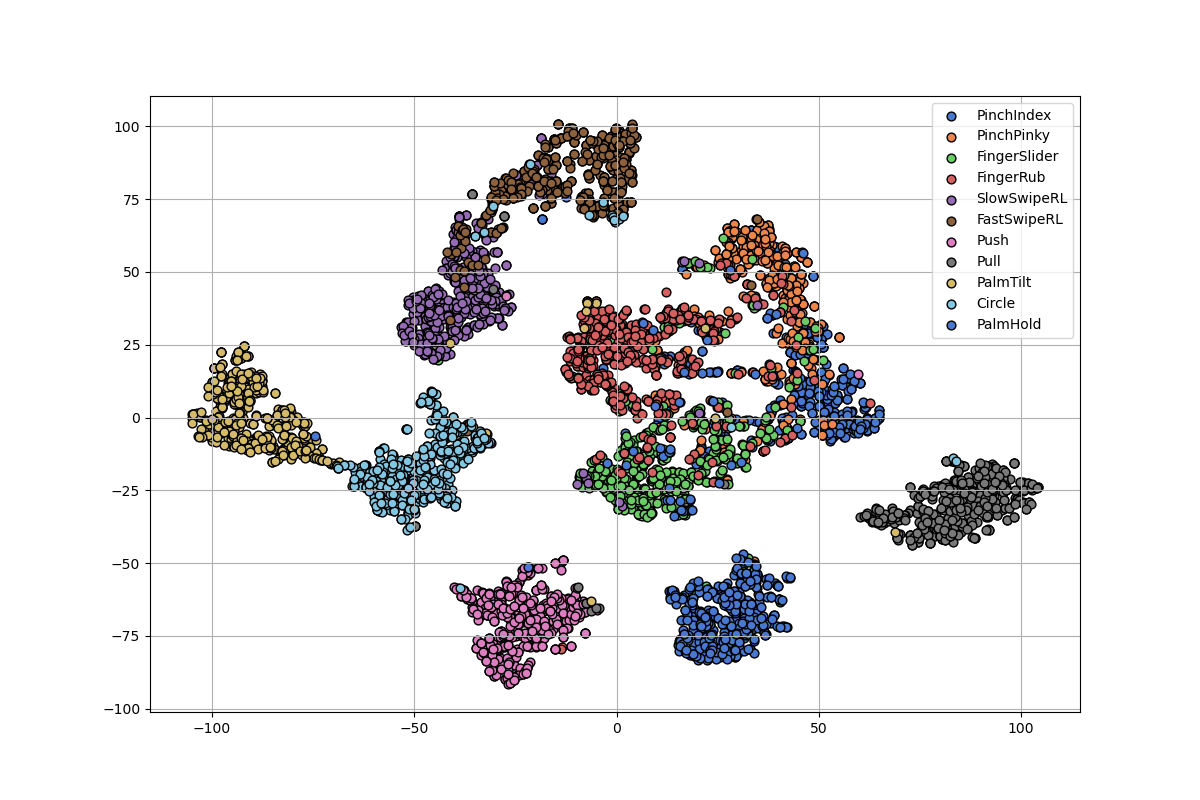}}}
    \caption{t-SNE visualization of the feature representations learned by L-FRADNet with fused RDI–RAI features and its single-input variants with RAI-only or RDI-only features on Soli and TinyRadar datasets.}
    \label{fig:tsne}
\end{figure*}

\section{Experimental Results and Discussions}
\deltxt{In this section, the analysis corresponding to the proposed algorithms (Fusion vs RDI Vs RAI) as well as in-depth ablation studies on backbone networks, MSECA model, and GMN model has been performed. We evaluate the following experiments on Soli and TinyRadar datasets using {$50:50$} data split protocol. Another standard protocol defined in literature is cross-validation in which we report results corresponding to cross-session, and cross-subject based experiments. Apart from standard evaluation settings, we present experiments based on cross-database evaluation so as to verify the applicability of our model across the datasets. As a matter of practical interest, we also evaluate the performance under occlusion. In the end, we have also reported the comparison of the proposed L-FRADNet with existing algorithms.} \addtxt{This section evaluates L-FRADNet on the Soli and TinyRadar datasets. Under the 50:50 train--test split, we compare RDI--RAI fusion with single-input RDI and RAI models, study the contribution of each component, compare L-FRADNet with existing single-modality and fusion methods, and visualize the learned features.} We further evaluate its generalization under cross-session, cross-user, and cross-radar settings, along with receiver-occlusion conditions. \deltxt{Finally, we compare L-FRADNet with existing RDI-based, RAI-based, and fusion-based methods.} \addtxt{Finally, we report the model size and memory use.} \deltxt{For all the settings, we report
the average accuracy ({\%}) as the metric on the target datasets.} \addtxt{In all cases, we report the overall accuracy (\%), i.e., the percentage of correctly classified test sequences, together with the accuracy of each gesture.} Gestures are indexed as G1–G11 according to the column order in Table~\ref{tab:1a}. Among these, G1 (Pinch Index), G3 (Finger Slide), G4 (Pinch Pinky), and G9 (Finger Rub) involve finger-level movements and are designated as micro-gestures.

\subsection{Performance Analysis: 50:50 Training-Testing Data Split}
\addtxt{The 50:50 split is a standard benchmarking protocol~\cite{wang2016interacting, berenguer2019gesturevlad}. For SOLI, we use the training--testing split provided with the dataset, whereas for TinyRadar, which contains a substantially larger volume of data, we randomly select 30\% of the entire dataset and divide it into training and testing subsets. On both datasets, we compare the proposed L-FRADNet with its single-input variants, L-FRADNet (RDI) and L-FRADNet (RAI), as well as the fusion-based model (Table~\ref{tab:1a}). The corresponding ROC curves are shown in Fig. S1 of the supplementary material.}

\textbf{[1] TinyRadar:}  \addtxt{On TinyRadar, L-FRADNet reaches an average accuracy of 87.97\%, which is 2.74\% higher than L-FRADNet (RDI) and 3.60\% higher than L-FRADNet (RAI).}  \addtxt{A gesture-wise analysis reveals that L-FRADNet (RDI) performs better than L-FRADNet (RAI) for gestures primarily distinguished by motion characteristics, such as G7 (Push), G8 (Pull), G2 (Palm Tilt), and G10 (Circle). In contrast, L-FRADNet (RAI) performs better for G1 (Pinch Index) and G4 (Pinch Pinky), which are distinguished mainly by changes in hand position and orientation. Combining RDI and RAI features improves the accuracy of 8 out of 11 gesture classes compared with the better-performing single-input model. For instance, the accuracy for G3 (Finger Slide) increases by 4.34 {\%} over L-FRADNet (RDI) and 2.97 {\%} over L-FRADNet (RAI). Similarly, for the coarse gesture G11 (Palm Hold), the corresponding gains are 3.66 {\%} and 6.63 {\%}, respectively. The largest gain is observed for G6 (Fast Swipe), with an improvement of 4.67 {\%} over the better-performing single-input model. The benefits of feature fusion are also evident for micro-gestures, particularly G1 (Pinch Index) and G4 (Pinch Pinky). By combining motion information from RDI with spatial information from RAI, the fused representation provides complementary cues for distinguishing gestures involving small finger movements. Such gestures may exhibit similar range and velocity characteristics, making them difficult to distinguish using either representation alone. Overall, the results indicate that RDI--RAI fusion benefits both micro-gestures and coarse gestures.}

\addtxt{The t-SNE plots in Fig.~\ref{fig:tsne}(d)--(f) further illustrate the effect of feature fusion. With fused features (Fig.~\ref{fig:tsne}(d)), samples belonging to the same class form more compact clusters, while samples from different classes exhibit better separation. The micro-gestures are also more clearly separated in the fused representation than in the RDI-only (Fig.~\ref{fig:tsne}(f)) and RAI-only (Fig.~\ref{fig:tsne}(e)) representations.}

\textbf{[2] Soli:} \deltxt{With feature fusion, L-FRADNet achieved a high performance of 97.28{\%} on Soli dataset.} \addtxt{With fusion, L-FRADNet reaches 97.28\% on Soli.} \deltxt{This performance is relatively higher than that of RDI and RAI counterparts.} \addtxt{This is higher than both single-input versions (96.92\% for L-FRADNet (RDI) and 87.02\% for L-FRADNet (RAI)).} Compared with the RAI-only model, fusion improves accuracy on coarser gestures such as G5 (Slow Swipe), G6 (Fast Swipe), G7 (Push), and G2 (Palm Tilt), while matching or slightly exceeding the RDI-only model on them. \deltxt{But on the other hand, feature fusion also aids the micro-gesture such as G9 (Finger Rub) to improve performance by 2.42{\%} and 1.61{\%} respectively.} \addtxt{Fusion also raises the micro-gesture G9 (Finger Rub) to 100\%, by 2.42\% over L-FRADNet (RDI) and 1.61\% over L-FRADNet (RAI).} \deltxt{Another key observation is that the performance for L-FRADNet-RAI is comparatively lower than that of RDI and fusion counterparts.} \addtxt{L-FRADNet (RAI) is the least accurate of the three models on Soli.} \deltxt{Reasoning behind this follows from the fact that range axis of the Soli radar is quite small, this results in limited space on feature map to capture angle interactions, resulting in degradation in performance.} \addtxt{We attribute this to the short range axis of the Soli radar, which leaves little room in the RAI to capture angle information.} \deltxt{However, this is further highlighted from the high and contrasting performance of L-FRADNet-RAI on TinyRadar dataset, whose radar has relatively much larger range.} \addtxt{In support of this, on TinyRadar, whose radar has a much longer range, L-FRADNet (RAI) comes close to L-FRADNet (RDI) (84.37\% vs.\ 85.23\%).} \deltxt{Consequently, for coarse gesture classes where velocity-based (Doppler) features are quite discriminative, increment in performance is specifically observed. Here, angle information fuses with motion characteristics so as to attain higher order representation which resulted in the so observed gain.} \addtxt{For coarse gestures, velocity (Doppler) features are already discriminative, and adding angle information to them gives a richer feature and a further gain.}  \deltxt{In order to validate the efficacy of feature-fusion, we have plotted t-SNE plots for L-FRADNet and its individual feature counterparts in {Fig.~\ref{fig:tsne}(a)--(c)}.} \addtxt{Fig.~\ref{fig:tsne}(a)--(c) shows the t-SNE plots for L-FRADNet and its single-input versions.} \deltxt{From the plots, it is evident that with fusion highly separated and intra-class clustered embeddings are obtained.} \addtxt{With fusion, the classes form compact and well-separated clusters.} \deltxt{Particularly, the classes G1--G4 remain separated in L-FRADNet ({Fig.~\ref{fig:tsne}(a)}), while the same is not observed for L-FRADNet-RDI ({Fig.~\ref{fig:tsne}(c)}) and L-FRADNet-RAI ({Fig.~\ref{fig:tsne}(b)}).} \addtxt{In particular, classes G1--G4 stay apart for L-FRADNet (Fig.~\ref{fig:tsne}(a)) but not for L-FRADNet (RDI) (Fig.~\ref{fig:tsne}(c)) or L-FRADNet (RAI) (Fig.~\ref{fig:tsne}(b)).} \deltxt{This is a representative measure of the fact that with fusion both spatiotemporal contexts as well as motion characteristics jointly result in richer representations.} \addtxt{This shows that combining position and motion information gives richer features.}

\begin{small}
\begin{table*}[ht]\tiny
\caption{Ablation study on individual performance of different components of L-FRADNet using Soli data set.}
\label{tab:hg2}
\begin{center}
\begin{tabular}{|c|c|c|c|c|c|c|c|c|c|c|c|c|c|c|}
\hline
Model & \begin{tabular}[c]{@{}c@{}}Parameters\\(in millions)\end{tabular} & \begin{tabular}[c]{@{}c@{}}Memory\\(in MB)\end{tabular} & \begin{tabular}[c]{@{}c@{}}Overall\\accuracy\end{tabular} & \begin{tabular}[c]{@{}c@{}}Pinch\\index\end{tabular} & \begin{tabular}[c]{@{}c@{}}Palm\\tilt\end{tabular} & \begin{tabular}[c]{@{}c@{}}Finger\\slide\end{tabular} & \begin{tabular}[c]{@{}c@{}}Pinch\\pinky\end{tabular} & \begin{tabular}[c]{@{}c@{}}Slow\\swipe\end{tabular} & \begin{tabular}[c]{@{}c@{}}Fast\\swipe\end{tabular} & Push &Pull & \begin{tabular}[c]{@{}c@{}}Finger\\rub\end{tabular} & Circle & \begin{tabular}[c]{@{}c@{}}Palm\\hold\end{tabular}\\ 
\hline
w/o RDI,RAI Backbone & 0.269 & 1.133 & 75.44 & 37.10 & 99.19 & 43.55 & 42.74 & 73.39 & 100.00 & 88.71 & 84.68 & 100.00 & 81.45 & 79.03\\
\hline
w/o RDI RAI  RDI Backbone & 0.439 & 1.91 & 90.18 & 96.77 & 99.19 & 54.84 & 66.94 & 63.71 & 96.77 & 99.19 & 87.10 & 91.94 & 86.29 & 87.90\\
\hline
w/o MSECA Dual-GMN & 1.181 & 15.32 & 88.78 & 79.03 & 86.29 & 80.65 & 77.42 & 77.42 & 98.39 & 96.77 & 89.52 & 95.16 & 98.39 & 97.58\\
\hline
Swap-RDI\& RAI & 1.189 &15.43 & 35.12 & 0.00 & 42.74 & 0.00 & .00 & 0.00 & 45.16 & 92.74 & 87.10 & 27.42 & 0.00 & 91.13\\
\hline 
w/o GMN & 0.19 & 2.50 & 94.86 & 85.48 & 100.00 & 87.90 & 89.52 & 96.77& 99.19 & 98.39 & 93.55 & 99.19 & 99.19 & 94.35\\ 
\hline
w/o MTA& 0.81 & 9.70 & 94.79 & 90.32 & 100.00 & 87.10& 87.10 & 92.74 & 99.19 & 99.19 & 96.77 & 99.19 & 99.19 & 91.94 \\ 
\hline
w/o MSECA & 1.40 & 16.48 & 95.52 & 91.94 & 100.00& 91.94 & 87.10 & 93.55 & 99.19 & 100.00 & 97.58 & 98.39 & 94.35 & 91.94\\ 
\hline
w/o MSECA \& GMN & 0.19 & 2.48 & 93.32 & 87.10 & 100.00 & 85.48 & 82.26 & 95.16 & 99.19 & 95.16 & 97.58 & 98.39 & 94.35 & 91.94\\ 
\hline
w/o ArcFace Loss & 1.40 & 16.50 & 92.74 & 91.13 & 97.58 & 83.87 & 76.61 & 92.74 & 96.77 & 98.39 & 90.32 & 98.39 & 97.58 & 96.77\\ 
\hline
\textbf{L-FRADNet (Proposed)} & 1.40 & 97.28 & 96.77 & 100.00 & 90.32 & 93.55 & 96.77 & 100.00 & 99.19 & 99.19 & 100.00 & 99.19 & 95.16\\
\hline
\end{tabular} 
\end{center}
\end{table*}
\end{small}

\subsection{Ablation Study on Individual Network Components of L-FRADNet}
\deltxt{To validate the architectural efficacy of the proposed fusion framework, we conducted a comprehensive ablation study on the L-FRADNet components using the Soli dataset.} \addtxt{To measure the effect of each part of L-FRADNet, we run an ablation study on the Soli dataset (Table~\ref{tab:hg2}).} \deltxt{This analysis justifies the necessity of our cascaded fusion strategy by isolating the contributions of the backbone, the Multi-scale Efficient Channel Attention (MSECA), and the Gesture Modeling Network (GMN). By systematically removing or substituting these modules, we demonstrate how each constituent optimizes the trade-off between parametric efficiency and gesture recognition accuracy.} \addtxt{We remove or replace the backbones, the MSECA, the GMN, and the ArcFace loss, individually or in combination, and record the change in accuracy and model size.}
\deltxt{Our experimental results indicate that the unified L-FRADNet architecture consistently outperforms its variant counterparts.} \addtxt{The proposed model (97.28\%, Table~\ref{tab:1a}) is more accurate than every reduced version.} \deltxt{A significant performance degradation is observed when the model is deprived of both the GMN and MSECA modules, as the network loses its capacity for robust temporal modeling and channel-wise feature enrichment.} \addtxt{Removing both the MSECA and the GMN lowers accuracy to 93.32\%, because the network loses both its channel reweighting and its temporal modeling.} \deltxt{This impact is most pronounced in micro-gestures and specific coarse gestures, where the absence of joint feature representations leads to a notable drop in classification precision.} \addtxt{The largest drops are on the micro-gestures Pinch Index and Pinch Pinky.} \deltxt{The individual contribution of the GMN{—}and specifically its MTA module{—}is critical for capturing the distinct temporal signatures inherent in gestures like Push, Pull, and Pinch Index.} \addtxt{The GMN, and in particular its MTA module, models the temporal pattern of each gesture: removing the GMN lowers accuracy to 94.86\%, with the largest drops on Pinch Index and Pull, and removing only the MTA gives a similar result (94.79\%).} \deltxt{Without these components, the network struggles to resolve the dynamic temporal structures of radar sequences.} \addtxt{Without them, the network has difficulty following how the radar signal changes over time.} \deltxt{Similarly, the removal of the MSECA module hinders the network's ability to refine and enrich the concatenated features, particularly for micro-gestures that rely on high-fidelity feature representations.} \addtxt{Removing the MSECA lowers accuracy to 95.52\%, with the largest drop on the micro-gesture Pinch Pinky, because the concatenated features are no longer refined.} \deltxt{Furthermore, replacing the Arc-Loss function with standard SoftMax loss resulted in a marked decrease in discriminative power, confirming that Arc-Loss is essential for enhancing inter-class variance and intra-class compactness.} \addtxt{Replacing the ArcFace loss with the standard softmax loss lowers accuracy to 92.74\%, which shows that ArcFace helps to keep each class compact and the classes apart.} These trends are also visible in the per-gesture accuracies of Table~\ref{tab:hg2}, particularly for the challenging micro-gestures. \deltxt{While the GMN introduces a higher parameter count, its inclusion is justified by the substantial gain in performance.} \addtxt{The GMN raises accuracy from 94.86\% to 97.28\%, which justifies its additional parameters.} \deltxt{Ultimately, the synergy between our novel lightweight backbones and the feature enrichment and temporal modeling modules allows L-FRADNet to maintain a compact footprint while achieving competitive accuracy.} \addtxt{Together, the lightweight backbones, the MSECA, and the GMN keep L-FRADNet small while giving competitive accuracy.}

\deltxt{The robustness of our Multi-scale Efficient Channel Attention (MSECA) module is further highlighted through an internal ablation on channel attention mechanisms. By integrating multi-scale cross-channel interactions at both local and global levels, MSECA outperforms standard ECA {\cite{wang2020eca}}.} \addtxt{Table~\ref{tab:hgn1} compares the MSECA with simpler channel attention. With only 39 parameters, the MSECA (97.28\%) is more accurate than ECA~\cite{wang2020eca} (96.48\%) and than versions with one kernel (96.92\%) or two kernels (95.52\%).} \deltxt{The synergy of multi-kernel convolutions within the MSECA module allows for more accurate capture of channel-wise characteristics, proving that our feature enrichment strategy is not only more efficient but also more effective at modeling complex spatiotemporal radar signatures than the alternative attention and fusion modules evaluated here.} \addtxt{The three-kernel design therefore gives the best accuracy at a very small cost in parameters.}

\begin{figure}[htb!]
\small
\centering
\includegraphics[width=1\linewidth]{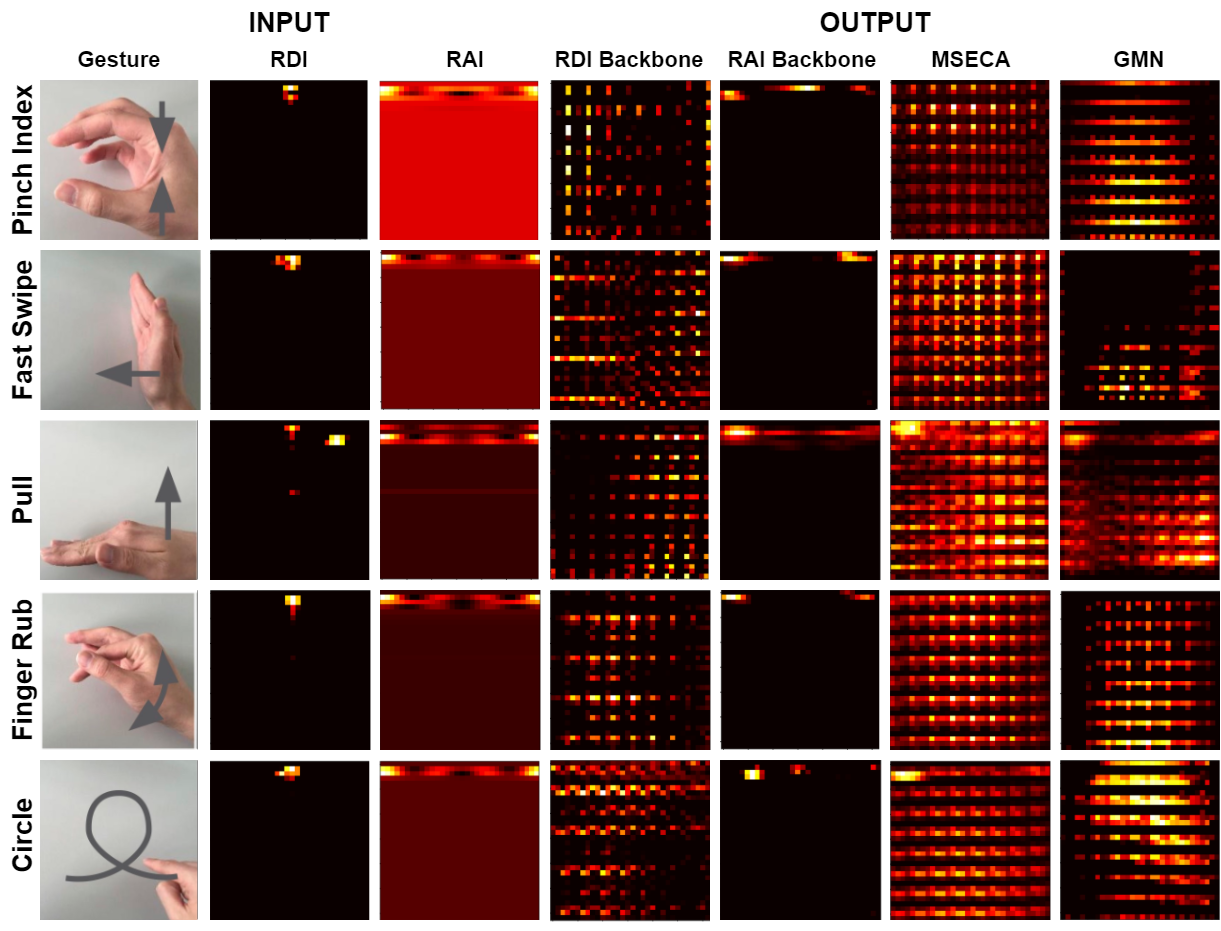} %
\caption{Feature map visualizations for hand gesture samples in the Soli testing set. The column from left to right refers to the raw samples, RD sequences, RA sequences, maps produced by RDINet, RAINet, MSECA, and GMN respectively}
\label{fig:vis}
\end{figure}

\subsection{Comparative Study with the State-of-the-Art (SOTA)}
\addtxt{We compare L-FRADNet with single-modality methods (Table~\ref{tab:1a}) and with dual-modality fusion methods (Table~\ref{tab:fusion_sota}).}

\textbf{1) Single-Modality Methods:} \deltxt{We first compare L-FRADNet with established methods evaluated on the Soli dataset under the 50:50 protocol ({Table~\ref{tab:1a}}).} \addtxt{Table~\ref{tab:1a} compares L-FRADNet with methods that learn from a single input: Soli, GVLAD, Res3DTENet, and HandNet use only the range-Doppler images provided with the Soli dataset.} L-FRADNet ($97.28\%$) outperforms the original Soli framework~\cite{wang2016interacting} by $10.11\%$ while consuming $97.60\%$ less memory, outperforms HandNet~\cite{wang2022low} by $5.29\%$, and is marginally more accurate than Res3DTENet~\cite{jaswal2021range} ($96.99\%$) with $86\%$ fewer parameters.

\deltxt{GVLAD{~\cite{berenguer2019gesturevlad}} attains a slightly higher average accuracy ({$98.24{\%}$} vs.{\ }{$97.28{\%}$}), but it relies on unsupervised representations that require multiple re-training stages, whereas L-FRADNet is trained end-to-end.} \addtxt{Compared with GVLAD~\cite{berenguer2019gesturevlad}, which relies on unsupervised representations that require multiple re-training stages, L-FRADNet is trained end-to-end.} L-FRADNet is also more accurate than GVLAD on Pinch Index ($96.77\%$ vs.\ $91.12\%$) and Palm Tilt ($100.00\%$ vs.\ $99.19\%$).

\addtxt{Within L-FRADNet, the RDI-only version already reaches 96.92\% with 1.32M parameters, close to Res3DTENet (96.99\%, 10.07M). Adding the RAI stream raises accuracy to 97.28\% for only 0.08M more parameters.}

\textbf{2) Dual-Modality Fusion Methods:} \deltxt{To further justify our architectural choices, we compared L-FRADNet against sophisticated fusion paradigms, as summarized in {Table~\ref{tab:fusion_sota}}.} \addtxt{Table~\ref{tab:fusion_sota} compares L-FRADNet with dual-modality versions in which the MSECA is replaced by existing attention or fusion modules, so all models use the same RDI and RAI inputs.} \deltxt{This include comparisons with Attentional Feature Fusion (IAFF) {\cite{dai2021attentional}}, Deep Feature Fusion Networks (DFFN) {\cite{hyperspectral}}, Coordinate Attention (CCA) {\cite{hou2021coordinate}}, and hybrid DPFF-SE configurations {\cite{chen2023dpff, zhang2022squeeze}}.} \addtxt{These are Attentional Feature Fusion (IAFF)~\cite{dai2021attentional}, Deep Feature Fusion Networks (DFFN)~\cite{hyperspectral}, Coordinate Attention (CCA)~\cite{hou2021coordinate}, and DPFF combined with SE~\cite{chen2023dpff, zhang2022squeeze}.} L-FRADNet achieves the highest overall accuracy among all alternative modules (97.28\%, against 87.17\% for the strongest alternative, CCA), while using fewer parameters than IAFF and CCA and a comparable number to DFFN and DPFF-SE.

\deltxt{When compared to IAFF {\cite{dai2021attentional}} and CCA {\cite{hou2021coordinate}}, our proposed method demonstrates enhanced discriminative power, particularly in resolving micro-gestures such as Pinch Index and Pinch Pinky.} \addtxt{Compared with IAFF and CCA, L-FRADNet is much more accurate on the micro-gestures Pinch Index and Pinch Pinky.} \deltxt{Furthermore, while the DFFN {\cite{hyperspectral}} and DPFF-SE {\cite{chen2023dpff, zhang2022squeeze}} frameworks utilize complex residual and polarization-based fusion, L-FRADNet exhibits more stable performance across the entire gesture set, avoiding the significant accuracy drops observed in other models for classes such as Palm Hold or Finger Slide.} \addtxt{DFFN and DPFF-SE use more complex residual and polarization-based fusion, yet they drop sharply on some classes, such as Palm Hold for DFFN (50.00\%) and Finger Slide for DPFF-SE (65.32\%), whereas L-FRADNet stays above 90\% on every gesture.} 

\begin{small}
\begin{table*}[ht]\tiny
\caption{Ablation study on performance of MSECA-Module}
\label{tab:hgn1}
\begin{center}
\begin{tabular}{|l|c|c|c|c|c|c|c|c|c|c|c|c|c|}
\hline
Model & \begin{tabular}[c]{@{}c@{}}MSECA\\parameters\end{tabular} & \begin{tabular}[c]{@{}c@{}}Overall\\accuracy\end{tabular} & \begin{tabular}[c]{@{}c@{}}Pinch\\index\end{tabular} & \begin{tabular}[c]{@{}c@{}}Palm\\tilt\end{tabular} & \begin{tabular}[c]{@{}c@{}}Finger\\slide\end{tabular} & \begin{tabular}[c]{@{}c@{}}Pinch\\pinky\end{tabular} & \begin{tabular}[c]{@{}c@{}}Slow\\swipe\end{tabular} & \begin{tabular}[c]{@{}c@{}}Fast\\swipe\end{tabular} & Push &Pull & \begin{tabular}[c]{@{}c@{}}Finger\\rub\end{tabular} & Circle & \begin{tabular}[c]{@{}c@{}}Palm\\hold\end{tabular}\\ 
\hline 
L-FRADNet MSECA (k1) & 3  & 96.92 & 96.77 & 97.58 & 91.94 & 89.52 & 97.58& 100 & 99.19 & 99.19 & 99.19 & 100.00 & 95.16\\ 
\hline
L-FRADNet MSECA (k1, k2)& 12 &  95.52 & 87.10 & 98.39 & 91.13& 89.52 & 98.39 & 98.39 & 99.19 & 98.39 & 99.19 & 99.19 & 91.94 \\ 
\hline
L-FRADNet – ECA\cite{wang2020eca} & 9 & 96.48 & 95.16 & 100.00 & 91.13 & 91.94 & 95.97 & 99.19 & 98.39 & 98.39 & 99.19 & 99.19 & 92.74\\ 
\hline
L-FRADNet (Proposed) 
(k1, k2, k3)
& 39  & 97.28 & 96.77 & 100.00 & 90.32 & 93.55 & 96.77 & 100 & 99.19 & 99.19 & 100.00 & 99.19 & 95.16\\ 
\hline
\end{tabular} 
\end{center}
\end{table*}
\end{small}

\begin{small}
\begin{table*}[ht]\tiny
\caption{Comparison of MSECA with alternative fusion modules within L-FRADNet on the Soli dataset}
\label{tab:fusion_sota}
\begin{center}
\begin{tabular}{|l|c|c|c|c|c|c|c|c|c|c|c|c|c|}
\hline
Model & \begin{tabular}[c]{@{}c@{}}Parameters\\(in millions)\end{tabular} & \begin{tabular}[c]{@{}c@{}}Overall\\accuracy\end{tabular} & \begin{tabular}[c]{@{}c@{}}Pinch\\index\end{tabular} & \begin{tabular}[c]{@{}c@{}}Palm\\tilt\end{tabular} & \begin{tabular}[c]{@{}c@{}}Finger\\slide\end{tabular} & \begin{tabular}[c]{@{}c@{}}Pinch\\pinky\end{tabular} & \begin{tabular}[c]{@{}c@{}}Slow\\swipe\end{tabular} & \begin{tabular}[c]{@{}c@{}}Fast\\swipe\end{tabular} & Push &Pull & \begin{tabular}[c]{@{}c@{}}Finger\\rub\end{tabular} & Circle & \begin{tabular}[c]{@{}c@{}}Palm\\hold\end{tabular}\\ 
\hline
Fusion with IAFF \cite{dai2021attentional}& 1.55 & 84.02 & 67.74 & 62.90 & 49.19 & 70.97 & 100.00 & 94.35 & 95.16 & 93.55 & 99.19 & 98.39 & 92.74 \\
\hline
Fusion with DFFN \cite{hyperspectral} & 1.21 & 80.28 & 67.74 & 91.13 & 81.45 & 68.55 & 79.84 & 95.97 & 71.77 & 90.32 & 98.39 & 87.90 & 50.00 \\
\hline
Fusion with CCA \cite{hou2021coordinate} & 1.56 & 87.17 & 73.39 & 99.19 & 90.32 & 65.32 & 79.84 & 99.19 & 98.39 & 90.32 & 91.13 & 91.94 & 79.84 \\
\hline
Fusion with DPFF and SE \cite{chen2023dpff} \cite{zhang2022squeeze}& 1.25 & 84.02 & 78.23 & 94.35 & 65.32 & 75.81 & 71.77 & 79.03 & 95.16 & 90.32 & 88.71 & 86.29 & 99.19 \\
\hline
L-FRADNet (Proposed) & 1.40 & 97.28 & 96.77 & 100.00 & 90.32 & 93.55 & 96.77 & 100.00 & 99.19 & 99.19 & 100.00 & 99.19 & 95.16 \\
\hline
\end{tabular} 
\end{center}
\end{table*}
\end{small}

\subsection{Qualitative Results}
\deltxt{Here, we qualitatively analyze the prominence of each of the components of L-FRADNet.} \addtxt{We now look at what each part of L-FRADNet learns.} \deltxt{We selected five gestures (Pinch Index, Fast Swipe, Pull, Finger Rub and Circle) bearing different characteristics along motion and then extracted feature map outputs for these gestures from L-FRADNet.} \addtxt{For five gestures with different motions (Pinch Index, Fast Swipe, Pull, Finger Rub, and Circle), Fig.~\ref{fig:vis} shows the feature maps after each module.} \deltxt{A key observation is worth noting from the {Fig.~\ref{fig:vis}} that the feature representation evolves module by module.} \addtxt{The features are refined step by step.} \deltxt{Firstly, the backbone network ({Fig.~\ref{fig:vis}}, column 4 and 5) the extracts important features along RDI and RAI.} \addtxt{First, the RDI and RAI backbones extract the main features (columns 4 and 5).} \deltxt{Then, the MSECA jointly undermines importance across feature channels ({Fig.~\ref{fig:vis}}, column 6).} \addtxt{Next, the MSECA reweights the feature channels by their importance (column 6).} \deltxt{Finally, the GMN corrects the temporal correspondence across the features ({Fig.~\ref{fig:vis}}, column 7).} \addtxt{Finally, the GMN models how the features change over time (column 7).} \deltxt{At broader level, coarse gestures (Fast Swipe, Pull) have more excitation along range-axis ({Fig.~\ref{fig:vis}}, row 2, 3).} \addtxt{Coarse gestures (Fast Swipe and Pull; rows 2 and 3) give strong responses along the range axis.} \deltxt{Specifically, for Pull gesture ({Fig.~\ref{fig:vis}}, row 3) range-output changes more dynamically, and is clearly visible across outputs of RDI, RAI backbone as well as that of GMN.} \addtxt{For Pull (row 3), the response changes strongly along the range axis over time, and this is visible in the outputs of both backbones and of the GMN.} \deltxt{In contrast, micro-gestures bear more significance across Doppler and Angle axis ({Fig.~\ref{fig:vis}}, row 1, 4).} \addtxt{Micro-gestures (rows 1 and 4), in contrast, respond mainly along the Doppler and angle axes.} \deltxt{Considering the case of Pinch Index ({Fig.~\ref{fig:vis}}, row 1), three-fold inference can be drawn {–} i) The RDI backbone extracts features which are excited along Doppler-axis but at specific parts of range-axis.} \addtxt{For Pinch Index (row 1), three points can be seen: i) the RDI backbone responds along the Doppler axis, but only at certain ranges;} \deltxt{ii) Particular angle regions are more highlighted in the feature output indicating prominence of angle-characteristics in differentiating between gestures.} \addtxt{ii) certain angle regions are highlighted, showing that angle helps to tell the gestures apart; and} \deltxt{iii) Similar to RDI and RAI backbones, both GMN and MSECA emphasize on features present across vertical-axis, i.e., across Doppler and Angle axis.} \addtxt{iii) like the backbones, the MSECA and the GMN focus on the vertical axis, i.e., the Doppler and angle axes.} \deltxt{In the same spirit, for Circle gesture ({Fig.~\ref{fig:vis}}, row 5), it can be noticed that specific angular positions are highlighted in RAI outputs, this feature representations extends across the outputs of MSECA and GMN.} \addtxt{Similarly, for Circle (row 5), certain angles are highlighted in the RAI output, and this pattern carries through to the MSECA and GMN outputs.}  

\begin{small}
\begin{table*}[ht]\tiny
\caption{Model complexity and classification accuracy (\%) using Soli and TinyRadar data sets for cross-validation evaluation.}
\label{tab:3b}
\begin{center}
\begin{tabular}{|l|c|c|c|c|c|c|c|c|c|c|c|c|c|c|}
\hline
Model & \begin{tabular}[c]{@{}c@{}}Parameters\\(in millions)\end{tabular} & \begin{tabular}[c]{@{}c@{}}Memory\\(in MB)\end{tabular} & \begin{tabular}[c]{@{}c@{}}Overall\\accuracy\end{tabular} & \begin{tabular}[c]{@{}c@{}}Pinch\\index\end{tabular} & \begin{tabular}[c]{@{}c@{}}Palm\\tilt\end{tabular} & \begin{tabular}[c]{@{}c@{}}Finger\\slide\end{tabular} & \begin{tabular}[c]{@{}c@{}}Pinch\\pinky\end{tabular} & \begin{tabular}[c]{@{}c@{}}Slow\\swipe\end{tabular} & \begin{tabular}[c]{@{}c@{}}Fast\\swipe\end{tabular} & Push &Pull & \begin{tabular}[c]{@{}c@{}}Finger\\rub\end{tabular} & Circle & \begin{tabular}[c]{@{}c@{}}Palm\\hold\end{tabular}\\ 
\hline 
\multicolumn{14}{|c|}{\textbf{TinyRadar dataset: Multi User Cross Validation (MU-CV)}}
\\
\hline
TinyRadarNN~\cite{scherer2021tinyradarnn} & 0.09 & 1.27 & 86.64 & - & - & - & - & -& - & - & - & - & - & - \\ 
\hline
L-FRADNet (Proposed)& 1.40 & 16.50 & 88.44 & 70.57 & 96.18 & 80.38 & 73.09 & 92.03 & 93.29 & 98.03 & 97.58 & 80.01 & 95.41 & 95.49\\ 

\hline
\multicolumn{14}{|c|}{\textbf{Soli dataset: Cross Session Validation (CSV) on 1 Subject}}
\\
\hline
Soli~\cite{wang2016interacting} & -- & 689 & 94.15 & 79.20 & 74.40 & 95.60 & 100.00 & 97.60 & 94.80 & 100.00 & 100.00 & 100.00 & 100.00 & 100.00\\ 
\hline
GVLAD~\cite{berenguer2019gesturevlad} & 1.2 & -- & 97.75 & 94.33 & 99.33 & 97.66 & 90.33 & 97.76& 100.00 & 100.00 & 99.66 & 100.00 & 99.66 & 99.66\\ 
\hline
HandNet~\cite{wang2022low} & 0.07 & 0.92 & 88.90 & 83.16 & 95.24 & 76.62 & 65.74 & 93.06 & 98.17 & 97.74 & 97.70 & 92.04 & 96.31 & 82.15\\
\hline
AIC~\cite{wang2022adaptive} & 1.05 & 12.37& 92.02 & 88.21 & 96.69 & 82.56 & 76.06 & 94.33 & 96.81 & 99.40 & 98.20 & 96.36 & 97.71 & 85.80\\
\hline
L-FRADNet (Proposed) & 1.40&	16.50&	97.08&	94.66&	100.00&	99.33&	84.00&	95.33&	100.00&	100.00&	99.33&	97.33&	99.33&	98.66\\
\hline
\multicolumn{14}{|c|}{\textbf{Soli dataset: Cross User Validation (CUV) on 10 Subjects}}
\\
\hline
Soli~\cite{wang2016interacting} & -- & 689 &  88.27	&70.80&	76.80&	83.20&	97.20&	80.40&	83.60&	94.80&	100.00&	100.00	&97.20	&86.82\\ 
\hline
GVLAD~\cite{berenguer2019gesturevlad} & 1.2 & -- & 91.38&	84.80	&98.40	&88.00&	78.40	&87.60	&99.20	&90.00	&99.20&	96.40&	93.99&	89.20\\ 
\hline
Res3DTENet~\cite{jaswal2021range} & 10.07 & 130 & 92.25	&89.12&	93.94&	92.20	&83.43&	84.66&	93.50&	97.68&	100.00&	95.78&	93.22&	91.84\\ 
\hline
HandNet~\cite{wang2022low} & 0.07 & 0.92 & 80.55&	68.59&	92.04&	60.72&	70.27&	75.98&	84.00&	92.34	&89.57&	86.66&	82.36&	83.53\\
\hline
AIC~\cite{wang2022adaptive} & - & - & 81.45 & 71.35 & 93.46 & 58.94 & 61.18 & 74.92 & 89.01 & 93.83 & 91.76 & 87.34 & 85.08 & 89.13\\
\hline
Binary SNN\cite{auge2021hand} & -	&-&	88.20&	-	&-&	-&	-&	-&	-&	-&	-&	-&	-&	-\\
\hline
L-FRADNet (Proposed) & 1.40	&16.50&	83.54&	87.00	&99.00&	68.00&	78.00&	84.00&	92.00&	83.00&	90.00&	99.00&	90.00&	93.00\\
\hline
\end{tabular} 
\end{center}
\end{table*}
\end{small}

\subsection{Performance Analysis: Cross Validation Evaluation}
\deltxt{It is essential to validate the generalizability of the proposed model with respect to bias for a particular subject, or a session.} \addtxt{We next test whether L-FRADNet generalizes to new sessions and new users.} \deltxt{Hence, we conduct cross-validation experiments as per the testing protocols mentioned in {\cite{wang2016interacting, scherer2021tinyradarnn}}.} \addtxt{We follow the cross-validation protocols of~\cite{wang2016interacting, scherer2021tinyradarnn}.} \deltxt{We consider 'Multi User Cross Validation' (MU-CV) for TinyRadar dataset while 'Cross User Validation' (CUV) and 'Cross Session Validation' (CSV) for Soli dataset.} \addtxt{We use Multi-User Cross-Validation (MU-CV) on TinyRadar, and Cross-Session Validation (CSV) and Cross-User Validation (CUV) on Soli.} \deltxt{The results obtained in this experiment have been presented in {Table~\ref{tab:3b}}.} \addtxt{Table~\ref{tab:3b} gives the results.}  

\subsubsection{MU-CV: TinyRadar} \deltxt{In the following experiment, 2-Fold cross-validation was conducted over the subset of data selected from TinyRadar.} \addtxt{We run 2-fold cross-validation on the selected subset of TinyRadar.} \deltxt{The proposed L-FRADNet model attained state-of-the-art 88.44{\%} average accuracy while benchmarking over {\cite{scherer2021tinyradarnn}} by a margin of 1.80{\%}, which in-turn utilized relatively simpler evaluation strategy {–} 80:20 (Training-Testing Split during cross-validation).} \addtxt{L-FRADNet reaches 88.44\%, which is 1.80\% higher than TinyRadarNN~\cite{scherer2021tinyradarnn}, although that model was evaluated with an easier 80:20 train--test split.} \deltxt{To gain further insights, we have plotted corresponding Confusion Matrix in {Fig. S2(a)}.} \addtxt{Fig. S2(a) in the supplementary material shows the confusion matrix.} \deltxt{It is evident from the same, that the proposed model finds it challenging it recognize micro-gestures (G1, G3, G4, G9).} \deltxt{Specifically, there remains a subtle discrepancy amongst the gesture classes Pinch Pinky and Pinch Index, as well as Finger Slider and Finger Rub.} \deltxt{Nevertheless, L-FRADNet capitalizing over feature-fusion and domain-specific gesture modeling, not only attains high end performance on palm-based gestures (Palm Tilt, Push, Pull and Palm Hold) but also achieves significant results on challenging micro-gestures.} \addtxt{L-FRADNet is above 95\% on the palm gestures (Palm Tilt, Push, Pull, and Palm Hold).} \deltxt{The reasoning behind this is inspired from the fact TinyRadar{’}s relatively longer-range dimension accommodates both rich Doppler characteristics and spatio-temporal contexts.} \addtxt{This is likely helped by TinyRadar's longer range axis, which captures both motion (Doppler) and position information.}

\subsubsection{CSV: Soli}
\deltxt{Within this protocol, the models are evaluated across different sessions of gesture collection.} \addtxt{In this protocol, the model is trained and tested on gestures recorded in different sessions.} L-FRADNet achieves $97.08\%$ average accuracy, outperforming Soli~\cite{wang2016interacting} ($94.15\%$), HandNet~\cite{wang2022low} ($88.90\%$), and AIC~\cite{wang2022adaptive} ($92.02\%$), and is close to GVLAD~\cite{berenguer2019gesturevlad} ($97.75\%$). \deltxt{The performance is specifically high for the challenging gestures G1, G2, and G3.} \addtxt{It is the most accurate of all methods on G1, G2, and G3.} \deltxt{As a matter of practical interest, it has been observed that challenging gesture vary more over different sessions; L-FRADNet achieving significant gains over challenging set of gesture illustrates its efficacy.} \addtxt{These results show that L-FRADNet copes well with changes between recording sessions.} \deltxt{This observation suggests the prominence of Arc-Loss in enforcing intra-class clustering upon same gestures captured in multi-session fashion.} \addtxt{This is consistent with the ablation study, in which the ArcFace loss raised accuracy by 4.54\% (Table~\ref{tab:hg2}).} \deltxt{Furthermore, L-FRADNet achieves significant performance for the other remaining gestures (G6-G11), hence again providing justifications upon its rich RDI-RAI feature modeling capabilities.} \addtxt{Accuracy is also high on G6--G11 (97.33--100\%), which supports the use of fused RDI and RAI features.} \deltxt{The same can be inferred from Confusion Matrix ({Fig. S2(b)}) plotted for one of the models under setting.} \addtxt{Fig. S2(b) in the supplementary material shows the confusion matrix for one of the CSV models.}

\subsubsection{CUV: Soli}
\deltxt{This experiment includes training the models across a certain set of subjects, while testing upon the gesture collected by another individual.} \addtxt{Here, the model is trained on some users and tested on a user it has not seen.} In this protocol, L-FRADNet attains $83.54\%$ average cross-validation accuracy, outperforming HandNet~\cite{wang2022low} ($80.55\%$) and AIC~\cite{wang2022adaptive} ($81.45\%$). \deltxt{However, it remains below Binary SNN{~\cite{auge2021hand}} ({$88.20{\%}$}), Soli{~\cite{wang2016interacting}} ({$88.27{\%}$}), GVLAD{~\cite{berenguer2019gesturevlad}} ({$91.38{\%}$}), and Res3DTENet{~\cite{jaswal2021range}} ({$92.25{\%}$}).} \deltxt{To gain more insights over the reason of lower performance, we analyze performance over each gesture.} \addtxt{We also examine the accuracy of each gesture.} \deltxt{To this end, we have also plotted Confusion Matrix in {Fig. S2(c)}.} \addtxt{Fig. S2(c) in the supplementary material shows the confusion matrix.} \deltxt{From the {Table~\ref{tab:3b}} and corresponding confusion matrix it is clear that L-FRADNet achieves benchmark performance on palm-based gestures G2 (Palm Tilt) and G11(Palm Hold).} \addtxt{As Table~\ref{tab:3b} shows, L-FRADNet is the most accurate method on the palm gestures G2 (Palm Tilt, 99.00\%) and G11 (Palm Hold, 93.00\%), and it reaches 99.00\% on the micro-gesture G9 (Finger Rub).} \deltxt{On the other hand, L-FRADNet faces severe challenges in micro-gestures such as G3 (Finger Slider) and G4 (Pinch Pinky).} \deltxt{These observations indicate that for low-personality sensitive gestures such as G2 and G11, L-FRADNet generalizes well, but it faces challenges for gestures wherein personality bias cannot be eliminated such as G3 and G4.} \deltxt{The reasoning behind this follows from the fact that RAI map feature creation is challenging for Soli radar due to limited range, this in-turn hinders in model learning low personality-sensitive features and hence degrades performance.} \deltxt{Nevertheless, this opens a research challenge {–} how to formulate RAI maps for the radars with low range dimensions.}

\begin{small}
\begin{table}[ht]\scriptsize
\caption{Classification accuracy (\%) for cross radar-sensor evaluation using Soli and TinyRadar data sets.}
\label{tab:4ba}
\begin{center}
\begin{tabular}{|l|l|l|}
\hline
Training Data & Testing Data   & Accuracy (\%) \\ \hline
Soli          & TinyRadar      & 51.80         \\ \hline
TinyRadar     & Soli (Rx: 0,1) & 57.62         \\ \hline
TinyRadar     & Soli (Rx: 1,2) & 55.93         \\ \hline
TinyRadar     & Soli (Rx: 2,3) & 54.98         \\ \hline
TinyRadar     & Soli (Rx: 3,0) & 53.00         \\ \hline
\end{tabular} 
\end{center}
\end{table}
\end{small}

\subsection{Cross-Radar Evaluation} 

\deltxt{In a practical case, the HGR algorithms will be deployed across multiple devices, having radars from different specification.} \addtxt{In practice, a gesture recognition model may be used on devices with different radars.} \deltxt{Hence, it is necessary to validate the performance of the proposed L-FRADNet under such cross-radar scenarios.} \addtxt{We therefore test L-FRADNet across radars.} \deltxt{To this end, this experiment explores the performance of model trained on Soli radar and tested upon the data from TinyRadar (Soli to Tiny) and vice-versa (Tiny to Soli).} \addtxt{We train the model on Soli and test it on TinyRadar (Soli to TinyRadar), and the reverse (TinyRadar to Soli).} \deltxt{The trained models are then used to extract embeddings from the training and testing data of the other dataset, while nearest neighbor (k = 1) is used facilitate matching between the embeddings.} \addtxt{The trained model extracts embeddings from the training and test data of the other dataset, and each test embedding is matched to its nearest training embedding (k = 1).}  \deltxt{Since, TinyRadar has only two receivers in-comparison with Soli{’}s four, we perform adequate zero-padding in the channel dimension for Soli training, TinyRadar evaluation.} \addtxt{TinyRadar has two receivers and Soli has four, so for Soli to TinyRadar we zero-pad the missing channels.} \deltxt{In contrast, for TinyRadar training and Soli evaluation, we select two of the four receiver channels and perform evaluation.} \addtxt{For TinyRadar to Soli, we use two of the four Soli receivers.} \deltxt{The corresponding results have been tabulated in {Table~\ref{tab:4ba}}.} \addtxt{Table~\ref{tab:4ba} gives the results.} \deltxt{It is evident from the results that the performance for both the cross-radar settings (Tiny to Soli and Soli to TinyRadar) remains quite comparable.} \addtxt{Both directions give similar accuracy.} \deltxt{This illustrates the high challenge in the setting, as earlier in intra-radar settings, Soli attained significantly higher average accuracy when compared against the results on TinyRadar.} \addtxt{This is a demanding test, because the two radars differ in the number of receivers and in the size of their range--Doppler maps.} \deltxt{Numerically, for the Soli to TinyRadar evaluation, the attained average accuracy is 51.80{\%}. while the best performance for Tiny to Soli experiment is 57.62{\%}.} \addtxt{Soli to TinyRadar gives 51.80\%, and the best TinyRadar to Soli result is 57.62\%.} Across the Soli receiver pairs, the two pairs that include receiver~1 give the highest accuracies ($57.62\%$ for Rx~0,1 and $55.93\%$ for Rx~1,2), whereas the remaining pairs are lower ($54.98\%$ for Rx~2,3 and $53.00\%$ for Rx~3,0). \deltxt{TinyRadar's capture geometry is therefore closest to the Soli pair {Rx~0,1,} possibly because most gestures are performed towards the left or centre of the sensor, where {receivers~0} {and~1} are located.} \deltxt{As a concluding note, we would like to highlight that there remains a subtle gap to attain radar-invariant HGR, while these results serve the motivation.} \addtxt{These results provide a cross-radar baseline for future work on radar-independent gesture recognition.}

\begin{small}
\begin{table}[ht]\scriptsize
\caption{Classification accuracy (\%) for Evaluation under occlusion using Soli data sets.}
\label{tab:4b3}
\begin{center}
\begin{tabular}{|l|l|l|}
\hline
Training Receiver & Testing Receiver     & Accuracy (\%) \\ \hline
0,1,2,3           & 1,2 (Inner Receiver) & 74.78         \\ \hline
0,1,2,3           & 0,3 (Outer Receiver) & 73.82         \\ \hline
\end{tabular} 
\end{center}
\end{table}
\end{small}
\subsection{Evaluation under Receiver Occlusion} 
\deltxt{It is possible that some of the receivers of the radar can become faulty or get occluded.} \addtxt{Some radar receivers may fail or be blocked.} \deltxt{To simulate such conditions and infer performance in these challenging scenarios, we train L-FRADNet with all the four receiver channels but during evaluation remove two of them.} \addtxt{To simulate this, we train L-FRADNet with all four receivers and remove two of them at test time.} \deltxt{For the purpose, 50-50 training-testing protocol is followed, and specifically for the testing part we consider two cases {–} Receiver: 1,2 (inner-receivers) and Receiver: 0,3 (outer receivers).} \addtxt{We use the 50:50 split and test two cases: the inner receivers (1 and 2) and the outer receivers (0 and 3).} \deltxt{The results obtained in this experiment have been presented in {Table~\ref{tab:4b3}}.} \addtxt{Table~\ref{tab:4b3} gives the results.} \deltxt{The receivers at inner-end attain and outer-end attain comparable average accuracies of 74.78{\%} and 73.82{\%} respectively.} \addtxt{The inner and outer receivers give similar accuracies of 74.78\% and 73.82\%, respectively.} \deltxt{However, a slight superiority of inner-receivers elucidates that more gesture specific content is captured by these receivers.} \deltxt{It is also important to highlight that, these results are significantly inferior with ones achieved with all four receiver channels (97.28{\%} - {Table~\ref{tab:1a}}, row 6) and hence the same emphasizes the prominence of all four receivers.} \addtxt{L-FRADNet thus retains 73.82--74.78\% accuracy with half of its receivers removed, compared with 97.28\% with all four receivers (Table~\ref{tab:1a}).}  \deltxt{Another aspect of this sub-section, is comparison of the obtained results with the ones from cross-radar evaluation. Under this comparison, model evaluated under occlusion outperform their cross-radar counterparts by large-margins.} \deltxt{This articulates upon the significant variability within gesture capturing mechanisms of different radars but at the same time arouses the need to achieve radar-invariant HGR models.}

\subsection{Parameters and Memory Usage}
\deltxt{Hand gesture recognition models must be lightweight so as to be deployed on embedded and other resource constrained devices.} \addtxt{Gesture recognition models must be small to run on embedded devices.} The number of parameters and memory requirements of the various models being compared are presented in Table~\ref{tab:1a} and Table~\ref{tab:3b}. The L-FRADNet model uses only $1.40$ million parameters and $16.50$~MB of memory, which is substantially less than Soli~\cite{wang2016interacting} ($689$~MB) and Res3DTENet~\cite{jaswal2021range} ($10.07$M parameters, $130$~MB), and comparable to GVLAD~\cite{berenguer2019gesturevlad} ($1.2$M parameters). Its single-stream variants, L-FRADNet (RDI) and L-FRADNet (RAI), require $1.32$ and $1.37$ million parameters, respectively (Table~\ref{tab:1a}). \deltxt{Unlike the models proposed in{~\cite{wang2016interacting, berenguer2019gesturevlad, jaswal2021range}}, L-FRADNet adds only a channel attention module ({$39$} parameters) and a temporal modelling network ({$0.40$} million parameters), and learns features in the temporal space through hierarchically structured, low-parametric CT-Conv and depthwise convolutions.} \addtxt{Besides its two backbones, L-FRADNet adds only the MSECA ($39$ parameters) and the GMN ($0.40$ million parameters), and the backbones themselves use CT-Conv and depthwise convolutions, which need few parameters.} \deltxt{This efficiency follows from the factorized operators: a {$3 \times 3 \times 3$} 3D convolution requires {$27\,C_{in}C_{out}$} weights, whereas CT-Conv ({Eq.~\ref{eq:ct_operation}}) and the depthwise {$(2+1)$}D convolution ({Eq.~\ref{eq:depthwise_2plus1}}) decompose this kernel into smaller sub-kernels over factorized channel and spatio-temporal dimensions.} \addtxt{The saving comes from splitting large kernels into smaller ones: a $3 \times 3 \times 3$ 3D convolution needs $27\,C_{in}C_{out}$ weights, whereas CT-Conv (Eq.~\ref{eq:ct_operation}) and the depthwise $(2+1)$D convolution (Eq.~\ref{eq:depthwise_2plus1}) split this kernel into smaller kernels over the channel, spatial, and temporal dimensions.} Moreover, the fused model requires only marginally more parameters than either single-stream variant. \deltxt{These results show the practical utility of the L-FRADNet model with its lightweight architecture for resource constrained edge devices.} \addtxt{This makes L-FRADNet suitable for edge devices with limited resources.}

\deltxt{{\textbf{Limitations.}} L-FRADNet has two main limitations. First, its cross-user accuracy on Soli ({$83.54{\%}$}) is below that of larger models such as GVLAD{~\cite{berenguer2019gesturevlad}} ({$91.38{\%}$}) and Res3DTENet{~\cite{jaswal2021range}} ({$92.25{\%}$}), particularly on micro-gestures such as Finger Slide and Pinch Pinky; as discussed above, the short range axis of the Soli radar limits the information available for forming RAIs. Second, accuracy drops to {$51.80$}--{$57.62{\%}$} when the model is trained on one radar and tested on another ({Table~\ref{tab:4ba}}), showing that radar-invariant recognition remains an open problem. Addressing these through domain adaptation and improved RAI formation for short-range radars is left for future work.}

\section{Conclusion}
This work presented L-FRADNet, a lightweight dual-stream architecture for mmWave radar-based hand gesture recognition that fuses complementary motion and spatial-orientation information from range-Doppler and derived range-Angle representations. By integrating domain-specific lightweight backbones, multi-scale channel attention, and hierarchical temporal modeling, L-FRADNet achieves improved gesture discrimination with a compact footprint of 1.40 million parameters (16.50 MB), attaining 97.28 $\%$ 
and 87.97 $\%$ accuracy on the Soli and TinyRadar datasets, respectively. The framework retains 73.82–74.78 $\%$ accuracy under partial receiver occlusion, while cross-radar accuracy of 51.80–57.62 $\%$ highlights the challenges of generalization across heterogeneous radar configurations. Future work will explore generative data augmentation to accommodate variations in gesture sequences and user-specific gesture patterns.

\addtxt{\textbf{Supplementary Material.} Supplementary material comprises architecture details, ROC curves, and confusion matrices.}

\bibliographystyle{IEEEtran}
\bibliography{main}{}

\begin{thebibliography}{10}
\providecommand{\url}[1]{#1}
\csname url@samestyle\endcsname
\providecommand{\newblock}{\relax}
\providecommand{\bibinfo}[2]{#2}
\providecommand{\BIBentrySTDinterwordspacing}{\spaceskip=0pt\relax}
\providecommand{\BIBentryALTinterwordstretchfactor}{4}
\providecommand{\BIBentryALTinterwordspacing}{\spaceskip=\fontdimen2\font plus
\BIBentryALTinterwordstretchfactor\fontdimen3\font minus \fontdimen4\font\relax}
\providecommand{\BIBforeignlanguage}[2]{{%
\expandafter\ifx\csname l@#1\endcsname\relax
\typeout{** WARNING: IEEEtran.bst: No hyphenation pattern has been}%
\typeout{** loaded for the language `#1'. Using the pattern for}%
\typeout{** the default language instead.}%
\else
\language=\csname l@#1\endcsname
\fi
#2}}
\providecommand{\BIBdecl}{\relax}
\BIBdecl

\bibitem{wang2016interacting}
S.~Wang, J.~Song, J.~Lien, I.~Poupyrev, and O.~Hilliges, ``{Interacting with Soli: Exploring Fine-Grained Dynamic Gesture Recognition in the Radio-Frequency Spectrum},'' in \emph{Proceedings of the 29th Annual Symposium on User Interface Software and Technology}, 2016, pp. 851--860.

\bibitem{lien2016soli}
J.~Lien, N.~Gillian, M.~E. Karagozler, P.~Amihood, C.~Schwesig, E.~Olson, H.~Raja, and I.~Poupyrev, ``{Soli}: Ubiquitous gesture sensing with millimeter wave radar,'' \emph{ACM Transactions on Graphics (TOG)}, vol.~35, no.~4, pp. 1--19, 2016.

\bibitem{uzen2026rgb}
H.~{\"U}zen, ``{RGB} {F}usion of {M}ultiple {R}adar {S}ensors for {D}eep {L}earning-{B}ased {T}raffic {H}and {G}esture {R}ecognition,'' \emph{Electronics}, vol.~15, no.~1, p. 140, 2026.

\bibitem{hok2026system}
P.~Hok \emph{et~al.}, ``System-level design of an end-to-end neural framework for human activity recognition using fmcw radar,'' \emph{IEEE Transactions on Consumer Electronics}, 2026.

\bibitem{wang2022adaptive}
L.~Wang, Z.~Cui, Y.~Pi, C.~Cao, and Z.~Cao, ``{A}daptive framework towards radar-based diversity gesture recognition with range-{D}oppler signatures,'' \emph{IET Radar, Sonar \& Navigation}, 2022.

\bibitem{feng2025cmdn}
X.~Feng, P.~Chen, Y.~Weng, and H.~Zheng, ``{CMDN}: {C}ontinuous {H}uman {A}ctivity {R}ecognition {B}ased on {M}ultidomain {R}adar {D}ata {F}usion,'' \emph{IEEE Sensors Journal}, vol.~25, no.~6, pp. 10\,432--10\,443, 2025.

\bibitem{dhingra2019res3atn}
N.~Dhingra and A.~Kunz, ``{R}es3{ATN}-{D}eep 3d {R}esidual {A}ttention {N}etwork for {H}and {G}esture {R}ecognition in {V}ideos,'' in \emph{Proc. International Conference on 3D Vision (3DV)}, 2019, pp. 491--501.

\bibitem{kurtouglu2025human}
E.~Kurto{\u{g}}lu and S.~Z. Gurbuz, ``Human-centered fully adaptive radar for gesture recognition in smart environments,'' \emph{IEEE Transactions on Human-Machine Systems}, 2025.

\bibitem{zhang2018latern}
Z.~Zhang, Z.~Tian, and M.~Zhou, ``{Latern}: Dynamic continuous hand gesture recognition using {FMCW} radar sensor,'' \emph{IEEE Sensors Journal}, vol.~18, no.~8, pp. 3278--3289, 2018.

\bibitem{berenguer2019gesturevlad}
A.~D. Berenguer, M.~C. Oveneke, M.~Alioscha-Perez, A.~Bourdoux, and H.~Sahli, ``{GesturVLAD}: Combining unsupervised features representation and spatio-temporal aggregation for doppler-radar gesture recognition,'' \emph{IEEE Access}, vol.~7, pp. 137\,122--137\,135, 2019.

\bibitem{jaswal2021range}
G.~Jaswal, S.~Srirangarajan, and S.~{Dutta~Roy}, ``{R}ange-{D}oppler {H}and {G}esture {R}ecognition using {D}eep {R}esidual-3{D} {T}ransformer {N}etwork,'' in \emph{Pattern Recognition. ICPR International Workshops and Challenges}, 2021, pp. 311--315.

\bibitem{yu2020mmwave}
J.-T. Yu, L.~Yen, and P.-H. Tseng, ``mm{W}ave {R}adar-based {H}and {G}esture {R}ecognition using {R}ange-{A}ngle {I}mage,'' in \emph{Proc. IEEE Vehicular Technology Conference (VTC2020-Spring)}, 2020, pp. 1--5.

\bibitem{qiao2025radradar}
J.~Qiao, S.~Zhi, D.~Hu, and W.~Jiang, ``{RADR}adar: {R}ange-{A}ngle-{D}oppler {F}eature {C}ube {R}econstruction for {R}adar {S}cene {P}erception,'' \emph{IEEE Robotics and Automation Letters}, vol.~10, no.~7, pp. 7278--7285, 2025.

\bibitem{hazra2019short}
S.~Hazra and A.~Santra, ``Short-range radar-based gesture recognition system using 3d {CNN} with triplet loss,'' \emph{IEEE Access}, vol.~7, pp. 125\,623--125\,633, 2019.

\bibitem{li2021ctnet}
K.~Li, X.~Li, Y.~Wang, J.~Wang, and Y.~Qiao, ``{CT-Net}: Channel tensorization network for video classification,'' in \emph{International Conference on Learning Representations (ICLR)}, 2021.

\bibitem{kim2025lightweight}
T.~Kim, Y.~Jung, and S.~Lee, ``{L}ightweight {H}and {G}esture {R}ecognition {U}sing {FMCW} {RADAR} {W}ith {M}ultibranch {T}emporal {C}onvolutional {N}etworks and {C}hannel {A}ttention,'' \emph{IEEE Sensors Journal}, vol.~25, no.~19, pp. 37\,298--37\,311, 2025.

\bibitem{altmann2019learning}
M.~Altmann, P.~Ott, N.~C. Stache, and C.~Waldschmidt, ``Learning dynamic processes from a range-doppler map time series with {LSTM} networks,'' in \emph{2019 16th European Radar Conference (EuRAD)}.\hskip 1em plus 0.5em minus 0.4em\relax IEEE, 2019, pp. 13--16.

\bibitem{vaswani2017attention}
A.~Vaswani, N.~Shazeer, N.~Parmar, J.~Uszkoreit, L.~Jones, A.~N. Gomez, {\L}.~Kaiser, and I.~Polosukhin, ``{A}ttention {I}s {A}ll {Y}ou {N}eed,'' in \emph{Advances in Neural Information Processing Systems}, 2017, pp. 5998--6008.

\bibitem{deng2019arcface}
J.~Deng, J.~Guo, N.~Xue, and S.~Zafeiriou, ``{A}rc{F}ace: {A}dditive {A}ngular {M}argin {L}oss for {D}eep {F}ace {R}ecognition,'' in \emph{Proc. IEEE International Conference on Computer Vision and Pattern Recognition (CVPR)}, 2019, pp. 4690--4699.

\bibitem{xia2020multidimensional}
Z.~Xia, Y.~Luomei, C.~Zhou, and F.~Xu, ``{M}ultidimensional {F}eature {R}epresentation and {L}earning for {R}obust {H}and-{G}esture {R}ecognition on {C}ommercial {M}illimeter-{W}ave {R}adar,'' \emph{IEEE Transactions on Geoscience and Remote Sensing}, 2020.

\bibitem{scherer2021tinyradarnn}
M.~Scherer, M.~Magno, J.~Erb, P.~Mayer, M.~Eggimann, and L.~Benini, ``{T}iny{R}adar{NN}: {C}ombining {S}patial and {T}emporal {C}onvolutional {N}eural {N}etworks for {E}mbedded {G}esture {R}ecognition with {S}hort {R}ange {R}adars,'' \emph{arXiv preprint arXiv:2006.16281}, 2020.

\bibitem{amin2019hand}
M.~G. Amin, Z.~Zeng, and T.~Shan, ``Hand gesture recognition based on radar micro-doppler signature envelopes,'' in \emph{2019 IEEE Radar Conference (RadarConf)}.\hskip 1em plus 0.5em minus 0.4em\relax IEEE, 2019, pp. 1--6.

\bibitem{wang2019ts}
Y.~Wang, S.~Wang, M.~Zhou, Q.~Jiang, and Z.~Tian, ``{TS-I3D} {B}ased {H}and {G}esture {R}ecognition {M}ethod {W}ith {R}adar {S}ensor,'' \emph{IEEE Access}, vol.~7, pp. 22\,902--22\,913, 2019.

\bibitem{zhang2019u}
Z.~Zhang, Z.~Tian, Y.~Zhang, M.~Zhou, and B.~Wang, ``u-{D}eep{H}and: {FMCW} {R}adar-{B}ased {U}nsupervised {H}and {G}esture {F}eature {L}earning {U}sing {D}eep {C}onvolutional {A}uto-{E}ncoder {N}etwork,'' \emph{IEEE Sensors Journal}, vol.~19, no.~16, pp. 6811--6821, 2019.

\bibitem{jin2024gesture}
B.~Jin \emph{et~al.}, ``Gesture-mmwave: Compact and accurate millimeter-wave radar-based dynamic gesture recognition for embedded devices,'' \emph{IEEE Transactions on Human-Machine Systems}, vol.~54, no.~3, pp. 337--347, 2024.

\bibitem{kashiwagi2025selective}
K.~Kashiwagi and K.~Ichige, ``Selective clutter removal for {FMCW}-radar based hand gesture recognition system,'' \emph{IEEE Transactions on Radar Systems}, 2025.

\bibitem{tang2025advancing}
J.~Tang, X.~Xu, Y.~Xu, and Q.~Chen, ``{A}dvancing {R}adar {H}and {G}esture {R}ecognition: {A} {H}ybrid {S}pectrum {S}ynthetic {F}ramework {M}erging {S}imulation with {N}eural {N}etworks,'' \emph{arXiv preprint arXiv:2504.16423}, 2025.

\bibitem{eom2025gesture}
J.~Y. Eom and W.~S. Jeon, ``{G}esture {R}ecognition {W}ith mm{W}ave {FMCW} {R}adar {U}sing a {T}rajectory-{A}ware {G}raph {E}ncoder,'' \emph{IEEE Internet of Things Journal}, vol.~12, no.~24, pp. 54\,320--54\,334, 2025.

\bibitem{yi2025m2fm}
J.~Yi, H.~Zou, M.~Ling, and Y.~L. Murphey, ``{M2FM}: A multimodal fusion model for human action recognition with camera and millimeter-wave radar,'' \emph{IEEE Internet of Things Journal}, 2025.

\bibitem{wang2026location}
W.~Yong \emph{et~al.}, ``Location-independent hand gesture recognition with multi-dimensional feature fusion using frequency-modulated continuous wave radar,'' \emph{IEEE Transactions on Consumer Electronics}, 2026.

\bibitem{wang2020eca}
Q.~Wang, B.~Wu, P.~Zhu, P.~Li, W.~Zuo, and Q.~Hu, ``{ECA}-{N}et: {E}fficient {C}hannel {A}ttention for {D}eep {C}onvolutional {N}eural {N}etworks,'' in \emph{Proc. IEEE International Conference on Computer Vision and Pattern Recognition (CVPR)}, 2020.

\bibitem{hochreiter1997long}
S.~Hochreiter and J.~Schmidhuber, ``Long short-term memory,'' \emph{Neural Computation}, vol.~9, no.~8, pp. 1735--1780, 1997.

\bibitem{wang2022low}
L.~Wang, Z.~Cui, Y.~Pi, C.~Cao, and Z.~Cao, ``{L}ow personality-sensitive feature learning for radar-based gesture recognition,'' \emph{Neurocomputing}, vol. 493, pp. 373--384, 2022.

\bibitem{dai2021attentional}
Y.~Dai, F.~Gieseke, S.~Oehmcke, Y.~Wu, and K.~Barnard, ``Attentional feature fusion,'' in \emph{Proceedings of the IEEE/CVF Winter Conference on Applications of Computer Vision (WACV)}, 2021, arXiv:2009.14082.

\bibitem{hyperspectral}
W.~Song, S.~Li, L.~Fang, and T.~Lu, ``Hyperspectral image classification with deep feature fusion network,'' \emph{IEEE Transactions on Geoscience and Remote Sensing}, vol.~56, no.~6, pp. 3173--3184, June 2018.

\bibitem{hou2021coordinate}
Q.~Hou, D.~Zhou, and J.~Feng, ``Coordinate attention for efficient mobile network design,'' in \emph{Proceedings of the IEEE/CVF Conference on Computer Vision and Pattern Recognition (CVPR)}, 2021, pp. 13\,713--13\,722.

\bibitem{chen2023dpff}
J.~Chen, J.~Yang, Z.~Xie, and H.~Zhao, ``Dpff-net: Dual-polarization image feature fusion network for sar ship detection,'' \emph{IEEE Transactions on Geoscience and Remote Sensing}, vol.~61, pp. 1--13, 2023.

\bibitem{zhang2022squeeze}
J.~Zhang, I.~Ullah, J.~Wan, and X.~Wang, ``Squeeze-and-excitation laplacian pyramid network with dual-polarization feature fusion for ship classification in sar images,'' \emph{IEEE Geoscience and Remote Sensing Letters}, vol.~19, pp. 1--5, 2022.

\bibitem{auge2021hand}
D.~Auge, J.~Hille, E.~Mueller, and A.~Knoll, ``{H}and {G}esture {R}ecognition in {R}ange-{D}oppler {I}mages {U}sing {B}inary {A}ctivated {S}piking {N}eural {N}etworks,'' in \emph{Proc. IEEE International Conference on Automatic Face and Gesture Recognition (FG 2021)}, 2021, pp. 01--07.

\end{thebibliography}

\end{document}